\pdfoutput=1
\documentclass[12pt, a4paper]{article}

\usepackage[utf8]{inputenc}
\usepackage[margin=1in]{geometry}
\usepackage{graphicx}
\usepackage{amsmath, amssymb}
\usepackage{setspace}
\usepackage{cite}
\usepackage[inline]{enumitem}
\usepackage[T1]{fontenc}   
\usepackage{lmodern}       
\usepackage{tabularx}  
\usepackage{float}  
\usepackage{booktabs}   
\usepackage{array}      

\usepackage{authblk}
\PassOptionsToPackage{hyphens}{url}
\usepackage[hidelinks]{hyperref}
\hypersetup{
    pdftitle={Reinforcement Learning for AI Agents with Frozen LLMs},
    pdfauthor={Pranshu Chaurasia, Bhupati Bhupen Singh Mohanta, Rohan Antony Viji, Praveen Kumar Gupta, Nilanjan Adhikari},
    pdfkeywords={Reinforcement Learning, AI Agents, Multi Agent Systems, Retrieval Augmented Generation, Black Box Optimization, Frozen LLMs, Black-box LLM, Agent Orchestration, Credit Assignment, Policy Optimization, Agent Memory, Agentic RAG}
}

\title{\textbf{Reinforcement Learning for AI Agents with Frozen LLMs}}
\date{}

\author[1]{Pranshu Chaurasia}
\author[2]{Bhupati Bhupen Singh Mohanta}
\author[3]{Rohan Antony Viji}
\author[4]{Praveen Kumar Gupta}
\author[1]{Nilanjan Adhikari}

\affil[1]{Data Scientist (Socgen AI), Societe Generale Global Solution Centre, Bengaluru, India \authorcr \texttt{pranshuorian001@gmail.com}, \texttt{nilanjanadhikari889@gmail.com}}

\affil[2]{Member Technical Staff II, Nielsen Media India Private Limited, Bengaluru, India \authorcr \texttt{bhupatibsmohanta@gmail.com}}

\affil[3]{Dept. Elektrotechnik-Elektronik-Informationstechnik, Friedrich-Alexander-Universit\"at Erlangen-N\"urnberg, Erlangen, Germany \authorcr \texttt{rohanviji@gmail.com}}

\affil[4]{Department of Biotechnology, RV College of Engineering, Bengaluru, India \authorcr \texttt{praveenkgupta@rvce.edu.in}}

\begin{document}

\maketitle
\tolerance=9999
\emergencystretch=10pt
\hyphenpenalty=10000
\exhyphenpenalty=100
\begin{abstract}
   The growing use of large language model (LLM) based agents in practical applications today has created a need for optimization methods that improve performance without expensive model finetuning or direct access to model weights. Although reinforcement learning from human feedback (RLHF) has been effective in preference alignment of LLMs, in the majority of cases, it requires substantial computational resources, high cost, and access to internal model weights, making it difficult to apply when models are accessed only through APIs (which are closed source)  or resources are constrained. This chapter focuses on a line of research that applies reinforcement learning to external agent components, including prompts, memory, retrieval, routing, tool policies, and orchestration logic, rather than model weights. By optimizing prompts, routing policies, and workflow orchestration around LLMs, these methods improve agent performance without finetuning the base model.

We review three related domains that improve LLM-based black-box agents through reinforcement learning. First, black-box optimization and non-parametric techniques, which refine prompts and contexts through reinforcement learning without updating model weights. Second, reward-driven adapters for Retrieval Augmented Generation (RAG) pipelines that optimize what to retrieve, when to retrieve, and how to refine queries or context selection, thereby improving generation and task success. Third, enhancing the multi-agent frameworks with reinforcement learning.

Recent market conditions have strengthened the support to implement these methods, as AI infrastructure demand is tightening global memory and storage supply, with industry analysts warning that these constraints may persist for a long time. These conditions make scaling by full model training increasingly expensive, strengthening the case for methods that raise success rates while keeping  the project relatively inexpensive. Overall, this chapter provides a practical foundation for building AI agents that improve through experience in a cost-effective manner, offering an essential path forward as many foundation models become simultaneously more capable and less accessible.
\end{abstract}

\vspace{0.5em}

\section{Introduction}
The explosion in the use of Large Language Models (LLMs) based agents as the primary workhorse of autonomous agentic workflows has drastically changed how artificial intelligence is used in real-world applications. Currently, these agents are capable of working over an extended period of time, able to access and utilize external tools, able to interact with humans or other agents, and are not only dynamically but rapidly adapting to current environments, which goes far beyond their capability for text generation only. As these agents become common across all domains, the need to improve their performance and accuracy in a cost-effective manner has become very important. Reinforcement learning (RL) \cite{sutton1998} has become one of the de facto approaches to improve decision-making in agents. An agent repeatedly interacts with an environment, receives feedback in the form of rewards, and learns a policy that maximizes expected cumulative return. In complex domains, RL has delivered transformative capability gains. AlphaGo \cite{silver2016} has shown that through reinforcement learning (RL), it is now possible for an agent to supersede a human expert in complex tasks, here beating the European Go champion by combining supervised learning from human expert games with reinforcement learning from self-play and Monte Carlo tree search. To improve preference alignment in LLMs at the post-training stage after Supervised Finetuning, RL plays a vital role in reducing hallucinations, toxic responses, reducing bias, and aligning the response that calibrates to human preferences.
However, many of these approaches require settings in which the model itself is trainable. In many production environments, this assumption fails for multiple compounding reasons:
\begin{enumerate}
  \item API-Only Access (Proprietary Models) and Frozen Model Weights: In many production environments, models are accessed only through APIs, or the model weights remain frozen, making such preference alignment impractical or impossible.
  \item Compute and Engineering Cost:  Even when preference alignment is possible, training and validating large models (or their adapters) demands high computational and engineering resources, which might not be possible due to budget constraints. Even parameter-efficient approaches like LoRA/QLoRA, while reducing trainable parameters of the original weights, still require weight access as well as GPU infrastructure that many organizations lack.
  \item Rapid Model and Provider Iteration: Rapid model iteration by providers can shorten the useful lifetime of any costly adaptation effort.
  \item Pipeline-Level Performance: Fourth, Current production designs will often include multi-agent systems, tools, and planners, so optimizing a specific agent might not cascade the desired results in the overall pipeline.
  \item Data Security and Compliance: Regulations such as GDPR can prevent organizations from using sensitive information when retention policies are applicable. It is often impossible to log, store, or share these interaction traces needed for preference alignment and reward learning, making these strategies impractical.
\end{enumerate}

This chapter aims to address the aforementioned challenges by applying RL to the external agent components (such as prompts, retrieval, memory, tools, etc.), which we refer to as the orchestration layer, rather than focusing on updating the model weights. Consider an analogy that explains this point. Imagine a business analyst (here, an agent) who can provide strong recommendations on a specific company, but those recommendations depend entirely on the documents received or the way those questions are framed about the company. Supporting this analyst is a manager (the orchestration layer) that gathers relevant evidence (retrieval contexts and tool calls) and decides what to include and what not to include (memory or context building). The manager also chooses which specialist to consult (routing across models, tools, or subagents) and determines when to request corrections, require verification, etc. By improving the manager's decision-making through experience and feedback, the overall pipeline can substantially improve recommendations without changing the analyst's underlying expertise.

The paper is structured as follows: Section 2 covers Related Work and Landscape with Gaps across broader agent domains. Section 3 dives into taxonomy that organizes all surveyed methods along three axes. In Section 4, we dive into three methods with reinforcement learning that can improve agent performance without full finetuning along with the mathematical formulations. Section 5 consolidates the evaluations across all three method families and maps each method back to the taxonomy established in Section 3. Section 6 discusses practical applications of the methods from Section 4. In Sections 7 and 8 we discuss Limitations and Future Work, respectively, and conclude in Section 9.

\section{Research Landscape and Gaps}
\subsection{Post-Training Alignment: RLHF, DPO, and RL with Verifiable Rewards}
The landscape of applying reinforcement learning to LLMs has evolved rapidly since the release of the landmark InstructGPT \cite{ouyang2022instructgpt} paper in 2022. InstructGPT showed that RLHF could produce a remarkably capable conversational LLM. This section aims to explore the current research landscape, organizing the literature around the three methodological themes introduced above while highlighting connections to its relative fields.
\par
Reinforcement Learning from Human Feedback (RLHF) was pioneered by Christiano et al. \cite{christiano2017} for general RL tasks and was later adapted to language models in InstructGPT by Ouyang et al. \cite{ouyang2022instructgpt} through training reward models from human preferences and then optimizing policies against those rewards using Proximal Policy Optimization (PPO) \cite{schulman2017ppo}. This pipeline is simplified by Direct Preference Optimization (DPO) \cite{rafailov2023}, where the explicit reward model is eliminated. Instead, the policy is optimized directly via a reparameterization in which rewards are defined implicitly through the policy itself. This reduced the complexity and instability of RLHF while achieving a similar level of performance.\cite{zhang2025rl4lrmsurvey}
\par
RL with Verifiable Rewards (RLVR) has been adopted for domains where correctness can be automatically verified. Mathematics and code generation represent two such areas, as rule-based verification is straightforward to implement. The success of DeepSeekR1 \cite{guo2025deepseekr1nature} has cemented the fact that RL on scale can, with rule-based, verifiable rewards, significantly enhance reasoning capabilities, using Group Relative Policy Optimization (GRPO) \cite{shao2024deepseekmath} rather than value function-based methods. However, access to full model weights is required by these methods. Black box optimization\cite{cheng2024bpo} techniques were developed in parallel to address these scenarios where only API access is available. Researchers working with closed-source models required methods to improve performance without modifying internal parameters or accessing the model weights.
\par
Since the methods discussed require gradient access to model parameters, they are not applicable when organizations lack compute resources for fine-tuning, or models are accessed only through APIs for proprietary models. To address this issue, we focus on external RL methods that optimize around frozen models: prompt policies, retrieval controllers, routing decisions, and coordination strategies that improve agent performance without modifying model weights.

\subsection{Prompt Optimization: From Search Heuristics to Learned Policies}
Different approaches to prompt optimization were motivated by the observation that LLM outputs are significantly influenced by the phrasing of the words. The accuracy of the response can vary substantially depending on the specific phrasing used in the prompts. Chain-of-Thought (CoT) prompting demonstrated that including intermediate reasoning steps substantially improves performance on mathematics, commonsense, and symbolic reasoning tasks \cite{wei2022cot}. Kojima et al. \cite{kojima2022zeroshot} discovered that simply appending "Let's think step by step" to prompts, an approach of Zero Shot Chain of Thoughts, boosted InstructGPT's accuracy on MultiArith from 17.7\% to 78.7\% and on GSM8K from 10.4\% to 40.7\%.
\par
Automatic Prompt Engineer (APE) \cite{zhou2023ape} treats the LLM itself as a proposal mechanism, generating candidate prompts and selecting the best performers. APE matched or exceeded human performance on 24/24 Instruction Induction tasks and 17/21 curated BIG-Bench tasks. Building on this, OPRO \cite{yang2024opro} frames the LLM as an optimizer that receives a meta-prompt which contains the optimization route (previous prompts and their scores), and the LLM proposes new candidates intended to improve upon the history.
\par
InstructZero \cite{chen2024instructzero} addresses the challenge of optimizing prompts for closed-source LLMs using a smaller model. The optimization reframes the combinatorial problem as continuous optimization over a soft prompt p. On the "Letters List" task, InstructZero achieved 100\% accuracy, whereas the manual prompt scored 0\%. PromptBreeder \cite{fernando2024promptbreeder} applied evolutionary strategies, maintaining populations of task prompts and mutation prompts that co-evolve. PROMST \cite{chen2024promst} specifically targeted multi-step agent tasks where single-step methods fall short. The authors used human-designed feedback templates covering eight failure modes: syntax errors, infinite loops, collisions, out-of-bounds movements, incorrect operation sequences, timeout violations, invalid actions, and non-existent object references, and measured prompt quality using a lightweight 148M parameter Longformer model \cite{beltagy2020longformer}. Across five different LLMs, PROMST improved over the baseline methods by 10.6\% to 29.3\%. Table~\ref{tab:non_rl_prompt} summarizes these methods. 
\begin{table}[H]
    \centering
    \caption{Summary of non-RL black-box prompt optimization methods.}
    \resizebox{\textwidth}{!}{%
    \begin{tabular}{|c|c|c|c|c|}
        \hline
        \textbf{Method} & \textbf{What It Optimizes} & \textbf{Search Mechanism} & \textbf{Trains Parameters} & \textbf{Agent-Focused} \\
        \hline
        APE \cite{zhou2023ape} & Task instructions & LLM proposal + scoring & No & No \\
        \hline
        OPRO \cite{yang2024opro} & Task instructions & LLM-as-optimizer & No & No \\
        \hline
        InstructZero \cite{chen2024instructzero} & Soft prompts $\rightarrow$ instructions & Bayesian optimization & No & No \\
        \hline
        Promptbreeder \cite{fernando2024promptbreeder} & Task + mutation prompts & Evolutionary co-evolution & No & No \\
        \hline
        PROMST \cite{chen2024promst} & Multi-step agent prompts & Human feedback + score prediction & Yes (148M predictor) & Yes \\
        \hline
    \end{tabular}%
    }
    \label{tab:non_rl_prompt}
\end{table}
These methods demonstrate that prompts matter and can be improved without gradient access to the base model. However, they share fundamental limitations for agents as:
\begin{enumerate}
  \item High interaction cost: Black-box search can require hundreds to thousands of agent calls per prompt per task.
  \item No reusable policy: Success on one task doesn't transfer to another task. Each prompt triggers fresh searches that discard prior experience.
  \item Static behavior: Agent performance is state-dependent, and optimal choices change with intermediate tool results, retrieved evidence, and evolving state.
\end{enumerate}
A single static prompt rarely fixes tool-use failures, retrieval errors, or long-horizon credit assignment. Agent improvement requires policies that react to intermediate outcomes. To address this issue, Section 4.5 discusses RL-based approaches that reframe prompt and context engineering as learning a policy by giving an observation (task, retrieved evidence, tool outputs), choosing an action (prompt template selection, prompt modification, route to a tool) to maximize expected reward. These methods learn reusable policies rather than conducting a one-shot search.

\subsection{Retrieval-Augmented Generation and Agentic Retrieval}
RAG addresses hallucination and knowledge gaps by grounding generation in retrieved external evidence, and agentic RAG extends this with multi-step orchestration (iterative retrieval, optional tool/web search, etc.), extending it to different RAG components. In traditional/agentic rag a subset of areas where research directions span are:
\begin{itemize}
     \item \textbf{Fine-tuning-heavy approaches} such as Self-RAG, which trains a model to retrieve on demand and generate reflection tokens for critique and control \cite{asai2024selfrag}.
    \item \textbf{Policy-learning for retrieval control}, e.g., RL-optimized rerankers or retrieval controllers that adapt how many documents to fetch and in what order based on downstream answer quality \cite{sun2025dynamicrag} .
\end{itemize}
Even when retrieval helps, what to optimize is often underspecified in many agentic RAG pipelines. Query rewriting, chunk selection, reranking, context length, retrieval frequency, and termination decisions can all matter in optimizing an agentic rag. In some cases, fine-tuning a certain component approach of such RAG can result in incremental performance increase in the final generation, but even when RAG improvements are claimed, the concrete increments are often unclear:
\begin{itemize}
    \item What is the \textbf{state}? (Query? Retrieved docs? Reasoning history?)
    \item What is the \textbf{action space}? (Rewrite query? Select a text chunk? Stop document/context retrieval?)
    \item What \textbf{reward}? (At what time is it applied and the reward type? )
\end{itemize}
To address this issue we discuss explicit MDP formulations for RAG and the different methods to optimize RAG with RL in Section 4.6.
\subsection{Agent Memory and Multi-Agent Coordination}
Agent memory has emerged as a critical area today, bridging classical AI notions of memory with the context-window limitations of transformer architectures. Recent classifications distinguish agent memory from LLM memory (which concerns internal model state) and from Retrieval Augmented Generation (RAG). Agent memory is instantiated within an agent's ongoing interaction with an environment, continuously incorporating new information generated through the agent's own actions and environmental feedback into a persistent memory base \cite{hu2025memoryagents}. Memory systems serve three functional roles:
\begin{enumerate}[label=(\roman*)]
    \item Factual memory: records knowledge from agent and environment interactions.
    \item Experiential memory: incrementally enhances problem-solving capabilities through task execution.
    \item Working memory: manages workspace information during individual task instances.
\end{enumerate}
Several current research works learn memory selection policies. AgentFly \cite{zhou2025agentfly} uses Q-learning to predict whether a retrieved memory item will contribute to correct answers, learning retrieval policies through task rewards, while MemGuide \cite{du2025memguide} uses supervised fine-tuning of a smaller model to re-rank memory candidates based on downstream utility.

Complex real-world designs now increasingly require coordination among multiple agents specializing in multiple tasks. The integration of LLMs with multi-agent reinforcement learning (MARL) \cite{zhang2021marloverview} has addressed longstanding challenges in credit assignment \cite{nguyen2018creditassignment} and coordination. The traditional MARL methods often struggle to maintain sample efficiency and scalability when more agents are involved, along with rising task complexity. Zhang et al. \cite{zhang2024llamac} proposed LLaMAC, an actor-critic framework with internal and external feedback loops that improves token efficiency and coordination in large-scale LLM-based multi-agent decision-making. CTRL \cite{xie2025ctrl} trains a separate critic LLM via supervised fine-tuning and Group Relative Policy Optimization (GRPO) using execution feedback without human annotation, generating critiques to refine a fixed generator model's outputs. Recent analyses of LLM-based multi-agent systems report failures such as role non-compliance, inter-agent misalignment, and task derailment \cite{cemri2025masfail}. Survey work also highlights open problems in task allocation, negotiation under conflicting objectives, and scalable coordination \cite{han2024llmmas_openproblems}. We address this in Section 4.7, which motivates multi-agent RL when single-agent orchestration cannot solve decomposition/coordination reliably: role assignment, delegation, conflict resolution, and credit assignment across interacting agents.

\section{Taxonomy of Reinforcement Learning Methods for Frozen / Black-Box LLM Agents}
\begin{figure}[htbp]
    \centering
    \includegraphics[width=0.8\textwidth]{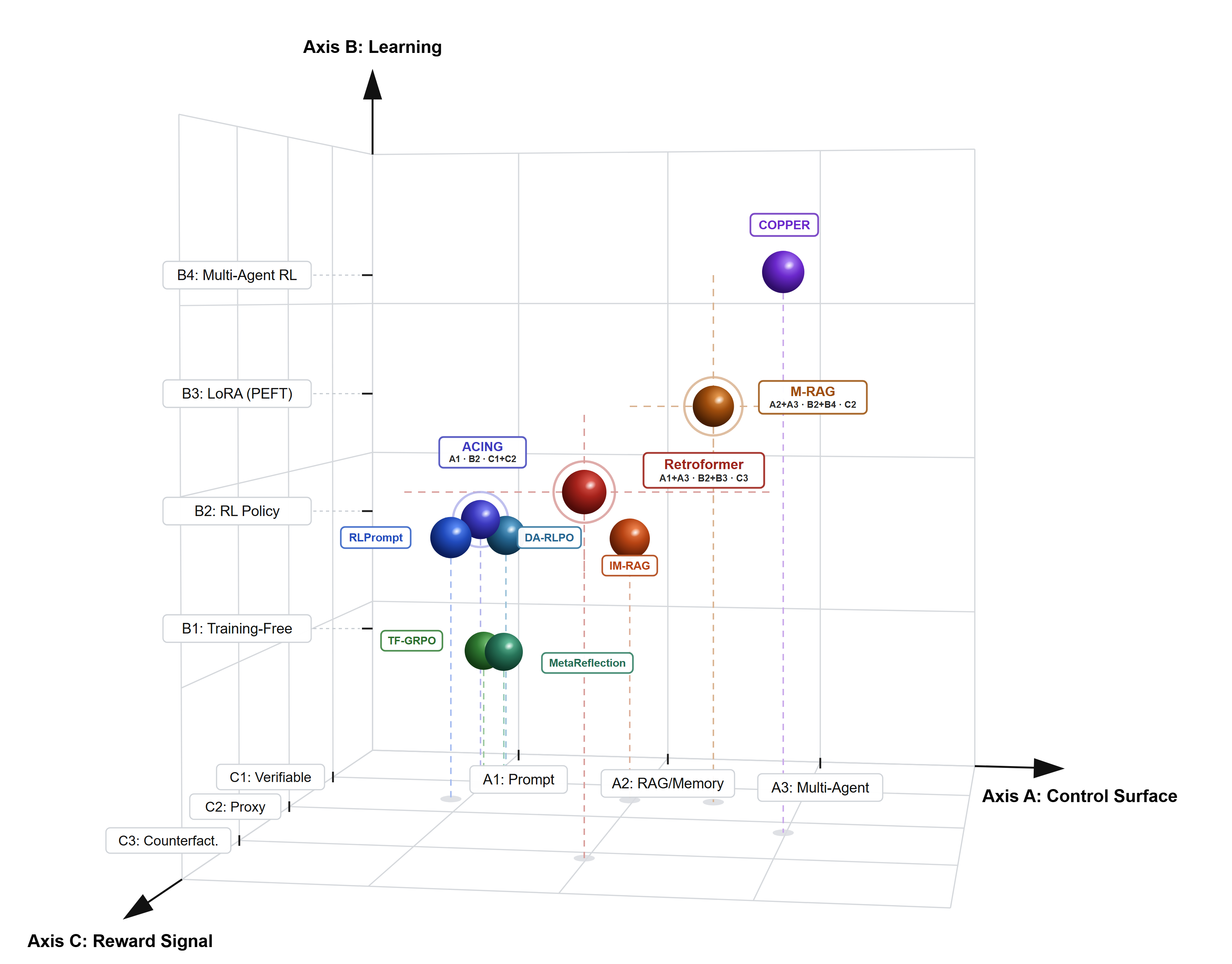}
    \caption{Taxonomy of Reinforcement Learning Methods for Frozen / Black-Box LLM Agents.}
    \label{fig:Section3_1}
\end{figure}

This section introduces a taxonomy that organises all surveyed methods along three axes, providing consistent terminology for the study in Section 4. We classify orchestration-layer RL methods along three axes as shown in Figure \ref{fig:Section3_1}.

The taxonomy is intentionally orchestration-centric; that is, methods are grouped by \begin{enumerate}[label=(\alph*)]
    \item which part of the orchestration layer is optimized,
    \item how learning is performed around an LLM, and
    \item which reward signals are used. 

\end{enumerate}

\textbf{Axis A: What Is Optimized in the control surface (which part of the orchestration layer is being improved)}
\begin{enumerate}
  \item[\textbf{A1.}] \textbf{Prompt/Context decisions}: prompt refinement/selection; context inclusion/exclusion; memory read/write policies.
 \item[\textbf{A2.}] \textbf{RAG decisions:} query rewriting; chunk selection; reranking; retrieval frequency; context-length allocation.
 \item[\textbf{A3.}] \textbf{Multi-agent Routing/Coordination decisions:} tool /model/sub-agent invocation; task decomposition; role assignment; conflict resolution; credit-assignment mechanisms.
\end{enumerate}

\textbf{Axis B: How Learning Is Performed Around a black-box LLM}
\begin{enumerate}
 \item[\textbf{B1.}] \textbf{Black-box / training-free optimization over discrete text or decisions:} query-only optimization of prompts or contexts in the training-free case, no parameters are learned but only search/selection is performed.
\item[\textbf{B2.}] \textbf{RL Policy learning:} train a separate orchestration policy $\pi(a \mid s)$ (and optionally a value/Q function) with PPO/actor--critic or Q-learning to choose prompt/context/retrieval/routing actions, while the LLM is treated as part of the environment and its weights are not updated.
\item[\textbf{B3.}] \textbf{Reward-driven lightweight adapter training:} Train a small adapter (e.g., reranker, query rewriter, router scorer, memory compressor) from reward feedback to improve intermediate scores/rewrites/features that influence downstream decisions (rather than directly selecting the orchestration action).
  \item[\textbf{B4.}] \textbf{Multi-agent policy learning:} Methods that learn option policies, high-level schedulers, or coordination policies across multiple agents.
\end{enumerate}

\textbf{Axis C: Which reward signal is used}
\begin{enumerate}
    \item[\textbf{C1.}] \textbf{Verifiable outcome rewards:} automated correctness checks (exact match, unit tests, constraint satisfaction); highest reliability, but limited to tasks with hard validators.
    \item[\textbf{C2.}] \textbf{Proxy / intermediate rewards:} heuristic metrics correlated with quality (e.g., retrieval precision/recall or relevance proxies, ROUGE/semantic similarity, grounding proxies); broader coverage but can be gamed/over-optimized under sustained optimization \cite{gao2023rmoveropt}.
    \item[\textbf{C3.}] \textbf{Credit-assignment shaped rewards (difference/counterfactual):} define reward as improvement across trials or marginal contribution per agent to attribute credit in multi-agent settings (e.g., COPPER-style counterfactual rewards) \cite{bo2024copper,castellini2021drpg}.
\end{enumerate}
With the taxonomy established, we proceed to Section 4, where we present mathematical foundations along with the technical details of each method organised by family.
\section{Reinforcement Learning Approaches for Agent Improvement Without Full Fine-Tuning}
Section 3 established a taxonomy along three axes: what is optimized (control surface), how learning is performed (mechanism), and which reward signal is used. This section first provides the common mathematical foundations that all methods share, then presents the technical details of each method family: prompt and context optimization, retrieval-augmented generation, and multi-agent coordination.

\subsection{Formal Definitions of Reinforcement Learning for LLM-Based Agents}
From the current research landscape, we can now establish mathematical formulations that unify these approaches. This section explores the core concept of how classical RL adapts to the Large Language Models. Key terms defined here are: 
\begin{itemize}
\item \textbf{Orchestration layer:}
External policies and logic that decide 
\begin{enumerate}[label=(\alph*)]
    \item what the LLM sees (instructions, context, retrieved passages, memory),
    \item what the system does next (tool calls, retrieval steps, verification),
    \item how multiple modules/agents coordinate.
\end{enumerate}
\item \textbf{Black-box optimization:}
optimization where the LLM's internal parameters $\theta$ are inaccessible, and the optimiser interacts only through the input--output interface, relying on function evaluations (scores/rewards) rather than gradients.
\item \textbf{Prompt/context policy ($\pi_P$):}
Controls how instructions and context are constructed before being passed to the LLM.
\item \textbf{Memory policy ($\pi_M$):} Governs what to write, retain, retrieve, or forget from agent memory systems.

\item \textbf{Routing policy ($\pi_R$):} Policy over which component to invoke (tool/ retriever/ model/ sub-agent) and when, including termination.
\end{itemize}
\subsection{Adapting Markov Decision Process to Large Language Models}
The LLMs are autoregressive models that are not inherently Markovian in the raw token sense. Though here, by defining the state as the full history (prompt plus generated tokens so far), the non-Markovian process is transformed into "Markovian" \cite{zhang2025rl4lrmsurvey,ryu2025rlllmcourse,kaelbling1998pomdp,xing2019pgmlec20}. This is summarized with Table~\ref{tab:mdp_granularity}.
\begin{table}[ht!]
\centering
\caption{MDP Formulations for LLMs at Different Granularities (adapted from \cite{zhang2025rl4lrmsurvey}).}
\begin{tabular}{|c|c|c|c|} 
 \hline
 Granularity & Action & Reward & Return \\ [0.9ex] 
 \hline
 Trajectory	 & entire sequence $\mathbf{y} = (y_1, \dots, y_T)$ & scalar $R(x, y)$ & $G = R(x, y)$ \\ [0.9ex] 
 \hline
 Token & token $y_t \in \mathcal{V}$  & $r_t = r(s_t, a_t)$ & $\sum_{t=1}^{T} \gamma^{t-1} r_t$ \\ [1.5ex] 
 \hline
 Segment/Step &  segment $y^{(k)}$ (e.g., sentence/step) & $r_k$ & $\sum_{k} \gamma^{k-1} r_k$ \\ [1.5ex] 
 \hline
 Turn (agent) & turn response $y^{(u)}$ per turn & $r_u$ & $\sum_{u} \gamma^{u-1} r_u$ \\ [1.5ex] 
 \hline
\end{tabular}
\label{tab:mdp_granularity}
\end{table}
\subsubsection{Terms Definition:}
\begin{itemize}
    \item \textbf{Prompt / input:} $x \sim \mathcal{D}$: an input prompt drawn from a task distribution $\mathcal{D}$. $x$ also corresponds to the initial state or environment context.
    \item \textbf{Generated sequence:} The agent produces a response token sequence \\ $y = (y_1, \dots, y_T)$, where $T$ is the generation length
(often terminating on an EOS token or a max-length constraint).
    \item \textbf{State (history/prefix):} Token-level state at time $t$ is defined as, \\ $s_t = (x, y_{<t}) = (x, y_1, \dots, y_{t-1})$
i.e., the prompt plus the tokens generated so far.
    \item \textbf{Action:} The token-level action at time $t$ is defined as $a_t = y_t \in \mathcal{V},$
where $\mathcal{V}$ is the vocabulary (action space). Other granularities are possible: an action can be a segment, a full turn, or an entire completion.
    \item \textbf{Transition dynamics (text-only generation):} For pure text generation (no tools), the transition is deterministic concatenation: $s_{t+1} = (x, y_{\le t}) = (s_t, a_t)$. In tool-using agents, transitions may also depend on external tool outputs or environment feedback, making dynamics nontrivial (and potentially stochastic).
    \item \textbf{Reward R:} Outcome (sequence-level) reward $R(x, y) \in \mathbb{R}$, assigned after a full completion.
    \item \textbf{Return G:} With step rewards, the discounted return is: 
\begin{equation}
    G := \sum_{t=1}^{T} \gamma^{t-1} r_t,
    \label{eq:return}
\end{equation}
where $\gamma \in (0, 1]$ is the discount factor. For finite-horizon episodic generation, $\gamma = 1$ is common; discounting can also be used to bias toward shorter completions.
\end{itemize}    

\subsubsection{Learning objective (policy over completions)}
Let $\pi_\theta(y \mid x)$ denote the agent's conditional distribution over completions $y$ given prompt $x$ from the above definitions. A standard objective is to maximize expected return, defined as:
\begin{equation}
    \max_\theta J(\theta) = \mathbb{E}_{x \sim \mathcal{D}, y \sim \pi_\theta(\cdot \mid x)} \left[ G(x, y) \right].
    \label{eq:objective}
\end{equation}

\subsection{Agent Systems: A Formal Definition (Single and Multi-Agents)}
Building on the aforementioned integration of MDP with LLMs, we define an agent system that covers both single-agent and multi-agent designs. This definition abstracts the internal language model and focuses on the agent--environment interaction interface \cite{hu2025memoryagents}. Let $\mathcal{I} = \{1, \dots, N\}$ denote the index set of agents. If $N=1$ it is a single-agent setting else if $N>1$ it is a multi-agent setting. Let $s_t \in \mathcal{S}$ denote the environment state at time $t$. Each agent $i \in \mathcal{I}$ takes an action $a_t^i \in \mathcal{A}^i$. Define the joint action as $a_t = (a_t^1, \dots, a_t^N) \in \mathcal{A}^1 \times \dots \times \mathcal{A}^N$. Let $\xi$ denote the task specification (goals, user evaluation, external constraints etc.).
\subsubsection{Environment dynamics}
The environment evolves according to a controlled stochastic transition model at each time step $t$:
\begin{equation}
    s_{t+1} \sim \Psi(s_{t+1} \mid s_t, a_t)
    \label{eq:transition_dynamics}
\end{equation}
where $a_t$ represents the action taken at time step $t$.
For multi-agent designs, each agent $i$ receives an observation $o_t^i$, constructed from:
\begin{itemize}
    \item the current environment state $s_t$
    \item the agent's visible interaction history $h_t^i$ (e.g., conversation/tool traces visible to agent $i$),
    \item the task specification $\xi$
\end{itemize}
A simple deterministic abstraction is: $o_t^i = O^i(s_t, h_t^i, \xi)$
\subsubsection{Action space (heterogeneous actions)}
A distinguishing feature of modern agent systems is that actions may be diverse, e.g.: Natural-language generation, Tool invocation, Planning actions, Environment-control actions, Communication actions.
\subsubsection{Agent policy}
Each agent $i$ follows a (typically stochastic) policy: $a_t^i \sim \pi_i(\cdot \mid o_t^i, m_t^i, \xi)$ \\
where $m_t^i$ is a memory-derived signal (e.g., retrieved long-term memory, scratchpad state, tool cache).
\subsubsection{Agent Trajectory}
A full execution induces a route: $\tau = (s_0, o_0, a_0, s_1, o_1, a_1, \dots, s_T)$ \\
where $o_t := (o_t^1, \dots, o_t^N) \quad \text{and} \quad a_t := (a_t^1, \dots, a_t^N)$ and $T$ is determined by
task termination conditions or system-specific stopping criteria.

\subsection{Memory System Definition}
\begin{figure}[ht]
    \centering
    \includegraphics[width=0.8\textwidth]{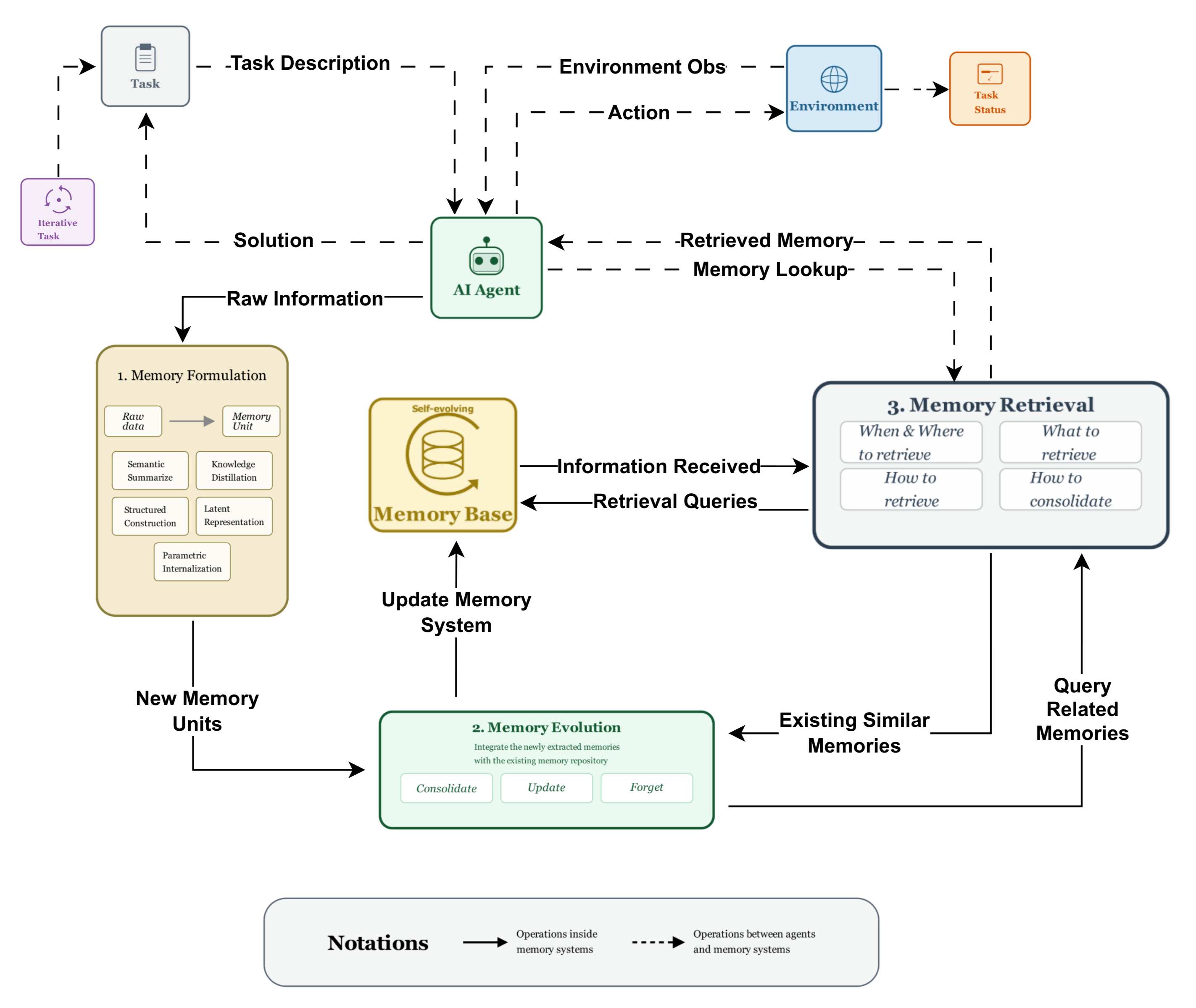}
    \caption{The operational dynamics of agent memory (adapted from \cite{hu2025memoryagents}).}
    \label{fig:Section3_5}
\end{figure}

The agent memory lifecycle is decompsed into three distinct sub-domains that is formation, evolution and retrival \cite{hu2025memoryagents} as shown in Figure \ref{fig:Section3_5}.
Let the agent's memory at time $t$ be an evolving state: $M_t \in \mathcal{M}$,
where $\mathcal{M}$ denotes the space of admissible memory configurations. No fixed constraints are assumed as $M_t$ may be a vector database, text buffer, key-value store, or graph store.
\subsubsection{Memory operations}
\begin{enumerate}[label=(\roman*)]
    \item \textbf{Memory Formation / Update} - The operator writes new information derived from the current interaction into memory (e.g., extracted facts, summaries, embeddings, tool results, reflections) defined by:
    \begin{equation}
    M_{t+1}^{\text{form}} := \text{Update}(M_t, o_t^i, a_t^i, r_t).
    \label{eq:message_update}
\end{equation}
    \item \textbf{Memory Evolution (consolidation / updating / forgetting)} - The operator maintains the memory base over time via operations such as consolidation, conflict resolution, de-duplication, compression, and forgetting/eviction of irrelevant information defined by:
    \begin{equation}
    M_{t+1} := \text{Evolve}(M_{t+1}^{\text{form}})
    \label{eq:message_evolve}
\end{equation}
    \item \textbf{Memory Retrieval} - The operator executes a task-aware retrieval process (query design, search strategy, filtering/re-ranking, and formatting) to return a relevant memory information $m_t^i$ that is injected into the agent's context for decision-making defined by:
    \begin{equation}
    m_t^i := \text{Retrieve}(M_t, o_t^i, \xi)
    \label{eq:message_retrieve}
\end{equation}
where the variables represent:
\begin{itemize}
\item $m_t^i:$ memory-derived signal returned to agent $i$ (retrieved items, summaries, compressed context, etc.).
    \item $t:$ discrete time index.
    \item $i \in \{1, \dots, N\}:$ agent index (omit $i$ in single-agent settings).
    \item $M_t:$ memory state at time $t$.
    \item $o_t^i:$ observation available to agent $i$ at time $t$ (e.g., dialogue context, tool outputs, environment signals).
    \item $a_t^i:$ action taken by agent $i$ at time $t$ (e.g., natural-language response, tool call, routing decision).
    \item $r_t:$ reward / feedback signal at time $t$ (if the system is trained with RL).
    \item $\xi:$ task specification / goal description.
\end{itemize}
\end{enumerate}

\subsubsection{The Black-Box Agents Problem}
The aim is to improve an agent system without updating the internal parameters of its core model/component here, which are model weights. The core weights of the model $f$ remain frozen, so gradients are not propagated into (or used to update) $f$. Learning is applied only to the surrounding orchestration layer of the agent. Let $\tau \sim \text{Agent}(x; f, \pi_P, \pi_M, \pi_R, \dots)$ denote the (possibly stochastic) execution by running the agent on task $x$ and the objective is to maximize:

\begin{equation}
    \max_{\pi_P, \pi_M, \pi_R, \dots} \mathbb{E}_{x \sim \mathcal{D}} \left[ R\left(\text{Agent}(x; f, \pi_P, \pi_M, \pi_R)\right) \right]
    \label{eq:optimization_objective}
\end{equation}
where the variables denote:
\begin{itemize}
    \item A fixed, black-box agent $f$, accessible only via queries (e.g., an API endpoint).
    \item An agent architecture $\text{Agent}(\cdot)$ specifying how $f$ is invoked together with tools, memory, and routing.
    \item A task distribution $\mathcal{D}$ over task instances $x$ (e.g., prompts, goals, environments).
    \item A reward function $R$ that scores an agent execution (often based on task success, correctness, cost, latency, or human preference). 
    \item where the learnable external components include:
    \begin{enumerate}[label=(\roman*)]
        \item Prompting / context policy $\pi_P$ (how instructions and context are constructed).
        \item Memory policy $\pi_M$ (what to write, retain, retrieve, or forget).
        \item Routing policy $\pi_R$ (which tools / sub-agents / models to call and when).
    \end{enumerate}
\end{itemize}

\subsection{Reinforcement Learning for Prompt and Context Optimization in LLM-Based Agents}
Black-box prompt and context engineering approaches such as \cite{cheng2024bpo,zhou2023ape,yang2024opro,chen2024instructzero,fernando2024promptbreeder,chen2024promst} share a common philosophy by treating the LLMs as a black box and optimizing components around the LLM to improve the results. By modifying the inputs, such as system instructions, retrieved context, tool descriptions, etc., these approaches work very well with proprietary LLMs such as the GPT and Claude series \cite{cheng2024bpo}, for which even modest fine-tuning can be operationally expensive.
\par
This method allows several benefits. First, the optimized artifacts are in text nature (prompts, templates), which makes them inspectable and easy to debug in production. Second, because these methods are not usually model-specific, it is possible to transfer the improvements across various proprietary LLMs too, with limited degradation as seen in BPO \cite{cheng2024bpo}, which reported consistent gains across multiple different API and open weight chat models without the need of full finetuning. However, modern agent workflows, which include multi-turn dialogue, planning, tool use, retrieval, and memory reveal multiple limitations of pure prompt optimization methods:
\begin{enumerate}[label=(\roman*)]
    \item High interaction cost and latency - Black-box query can require hundreds to thousands of LLM calls per prompt per task. In agents, evaluation often considers the pros and cons of tool calls, multiplying cost and latency.
    \item Many prompt search methods rely on fixed search methods; even when successful, they often do not learn reusable policies. New task distributions trigger new search runs that discard prior experience.
    \item Credit assignment across long prompts and pipelines - Production prompts and templates are very long, structured artifacts. When an agent fails even after multiple tool calls, it is difficult to attribute failure to a specific instruction. For example, a retrieval decision, especially in multi-component pipelines where errors can be propagated easily without being identified.
    \item Static behavior in a dynamic environment- Each search typically returns a single prompt, but agent performance is state-dependent. An optimal prompting and context choice change with intermediate tool results, retrieved evidence, and evolving state. This can compound the mismatch for agents, including noisy or delayed rewards and limited generalization across tasks \cite{liu2025rlposurvey}.
\end{enumerate}
\subsubsection{Motivation: From Search to Learning in LLM-Based Agents}
\begin{figure}[htbp]
    \centering
    \includegraphics[width=0.8\textwidth]{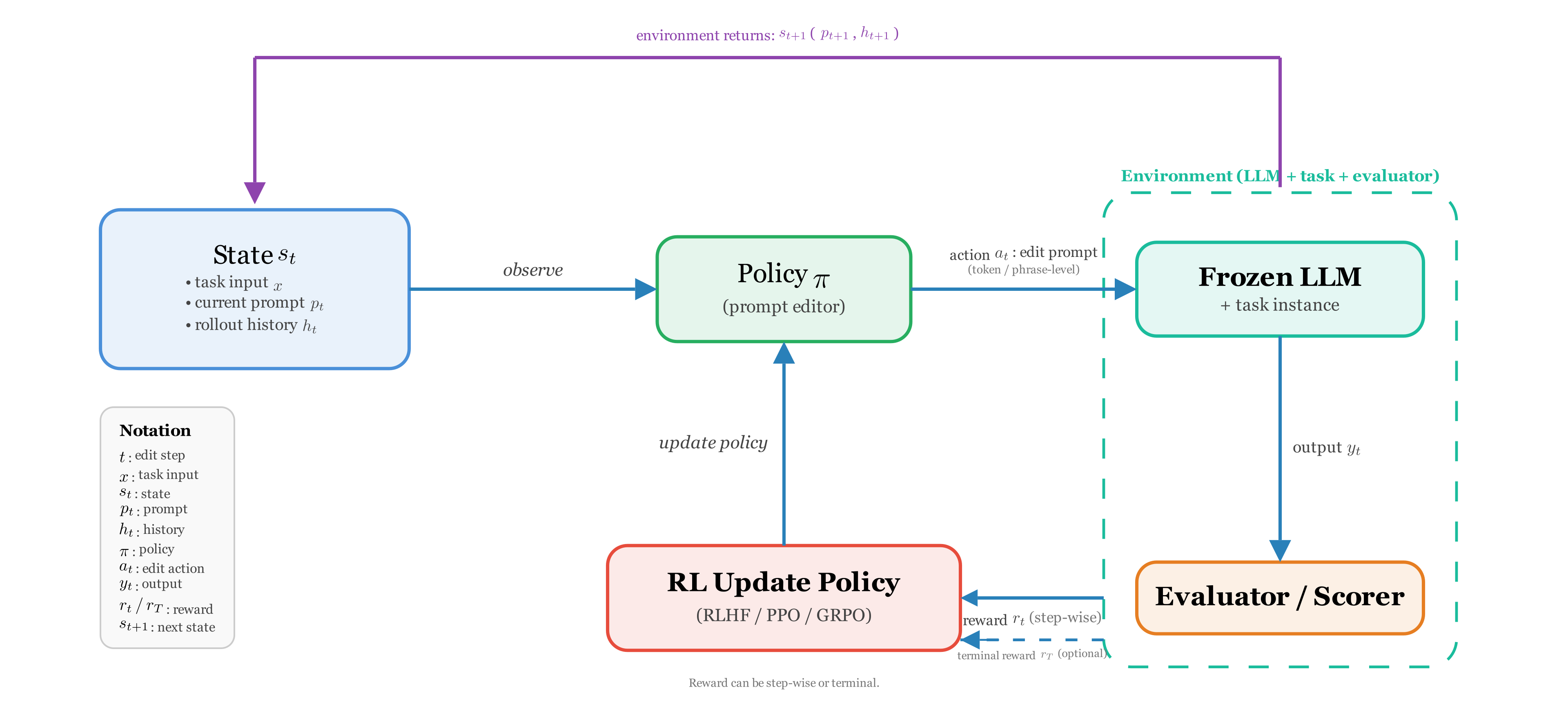}
    \caption{RL for Prompt and Context Optimization in LLM-Based Agents}
    \label{fig:rl_prompt_optimization}
\end{figure}

Reinforcement learning reframes prompt and context as learning a policy, provided an observation (task, retrieved evidence, tool outputs), choose an action (prompt template selection , prompt modification, route a tool ) to maximize expected reward. The State/Action/Reward formulation along with the block diagram is given in Figure \ref{fig:rl_prompt_optimization}:
\begin{itemize}
    \item \textbf{State ($s$):} Task input $x$ together with any intermediate context that are tool outputs, partial plans, retrieved documents, prior performance statistics.
    \item \textbf{Action ($a$):} A decision about the prompt or context: selecting, composing, or editing prompt text; choosing exemplars; updating an experience library. The specific action space varies by method.
    \item \textbf{Reward ($R$):} Task success or quality metric observed after the LLM processes the constructed input.
\end{itemize}

RL can improve performance in multiple ways without finetuning the LLM:
\begin{enumerate}[label=(\roman*)]
    \item learn a policy to generate or modify prompts for better performance
    \item learn external policies that decide what to retrieve, which tools to call, or which agent to route to
    \item learn memory/experience updates that change future behaviour through context.
\end{enumerate}

\subsubsection{Formulating prompt optimization as reinforcement learning: RLPrompt}
RLPrompt \cite{deng2022rlprompt} trains a small policy network to generate discrete prompts autoregressively while keeping the task language model frozen. The learned discrete prompt can be used for inference. RLPrompt addresses reward instability in prompt optimization using:
\begin{enumerate}[label=(\roman*)]
    \item input-specific reward normalization (z-scoring rewards per instance) and
    \item piecewise reward shaping to prevent degenerate prompt collapse.
\end{enumerate}

To overcome the intractability of direct optimization while maintaining black-box access to the LLM, prompt generation can be reformulated as a sequential decision-making problem amenable to reinforcement learning. An agent selects prompt tokens $[z_1, z_2, \ldots, z_T]$ one at a time, with each selection informed by the tokens already chosen. At time step $t$, the agent observes the partial prompt $\mathbf{z}_{<t}$ and selects the next token $z_t$ according to a policy $\pi(z_t \mid \mathbf{z}_{<t})$. After completing the entire prompt $\hat{\mathbf{z}}$, the agent receives a task reward $R(\mathbf{y}_{\text{LM}}(\hat{\mathbf{z}}, \mathbf{x}))$ based on the LLM's output. Parameterizing the policy with learnable parameters $\theta$, the objective becomes: 

\begin{equation}
\max_{\theta} \; R(\mathbf{y}_{\text{LM}}(\hat{\mathbf{z}}, \mathbf{x})), \quad \text{where} \quad \hat{\mathbf{z}} \sim \prod_{t=1}^{T} \pi_{\theta}(z_t \mid \mathbf{z}_{<t})
\label{eq:maxtheta}
\end{equation}

This formulation has a crucial advantage: it does not require modifying the base model's weights. The language model is treated as a black-box function that receives a prompt and produces an output; the RL algorithm learns by observing the rewards that result from different prompts, without ever differentiating through the model's parameters. This enables optimization for models whose gradients are too expensive to compute, such as models with hundreds of billions of parameters, or models available solely as inference APIs where no gradient information is exposed.

In Table~\ref{tab:prompting_comparison} we compare different prompt approaches discussed in RLPrompt against black box LLMs, whether it supports few-shot and zero-shot settings and prompts can be transferred between LLMs, and whether the resulting prompts are interpretable. Here, the column name "interpretable" means the prompt is represented as discrete text tokens that can be inspected and deployed directly, even if the token sequence may be opaque in meaning or gibberish to people, as observed in RLPrompt.Among gradient-free approaches, RLPrompt uniquely combines guided optimization with cross-model transfer while keeping the task LM frozen.

\begin{table}[ht]
    \centering
    \caption{Comparison of different prompting methods (adapted from \cite{deng2022rlprompt}).}
    \label{tab:prompting_comparison}
    \renewcommand{\arraystretch}{1.3} 
    
    \resizebox{\textwidth}{!}{
    \begin{tabular}{|l|c|c|c|c|c|c|c|c|}
        \hline
        \textbf{Method} & 
        \textbf{\small Frozen LMs} & 
        \textbf{\small Automated} & 
        \textbf{\small Gradient Free} & 
        \textbf{\small Guided Opt.} & 
        \textbf{\small Few-Shot} & 
        \textbf{\small Zero-Shot} & 
        \textbf{\small Transferable} & 
        \textbf{\small Interpretable} \\
        \hline
        Manual Prompt        & $\checkmark$ & $\times$     & $\checkmark$ & $\times$     & $\checkmark$ & $\checkmark$ & $\checkmark$ & $\checkmark$ \\
        \hline
        Instructions         & $\checkmark$ & $\times$     & $\checkmark$ & $\times$     & $\checkmark$ & $\checkmark$ & $\checkmark$ & $\checkmark$ \\
        \hline
        In-Context Demo      & $\checkmark$ & $\checkmark$ & $\checkmark$ & $\times$     & $\checkmark$ & $\times$     & $\checkmark$ & $\checkmark$ \\
        \hline
        Discrete Enumeration & $\checkmark$ & $\checkmark$ & $\checkmark$ & $\times$     & $\checkmark$ & $\checkmark$ & $\checkmark$ & $\checkmark$ \\
        \hline
        AutoPrompt           & $\checkmark$ & $\checkmark$ & $\times$     & $\checkmark$ & $\checkmark$ & $\times$     & $\checkmark$ & $\checkmark$ \\
        \hline
        Soft Prompt Tuning   & $\checkmark$ & $\checkmark$ & $\times$     & $\checkmark$ & $\checkmark$ & $\times$     & $\times$     & $\times$     \\
        \hline
        RLPrompt \cite{deng2022rlprompt} & $\checkmark$ & $\checkmark$ & $\checkmark$ & $\checkmark$ & $\checkmark$ & $\checkmark$ & $\checkmark$ & $\checkmark$ \\
        \hline
    \end{tabular}
    }
\end{table}

\subsubsection{Actor-critic methods for black-box instruction learning: ACING}
ACING \cite{kharrat2025acing} formulates instruction learning as a continuous-action RL problem (a continuum bandit): the actor outputs a continuous vector $a \in [0,1]^{d'}$, which is projected and decoded into a discrete instruction by a frozen decoder model; the instruction is then evaluated by an LLM to produce a reward. Only the lightweight actor/critic is trained. The authors mention that "ACING is the first approach to apply off-policy, continuous-action actor-critic reinforcement learning to instruction learning in black-box LLMs, using lightweight actor and critic neural networks (rather than LLMs), making the approach both efficient and widely applicable".

ACING adopts maximum entropy reinforcement learning to encourage systematic exploration. The policy objective augments expected reward with an entropy term:
\begin{equation}
\min_{\theta} J_\pi(\theta) = \mathbb{E}_{\mathbf{a} \sim \pi(\cdot; \theta)} \left[ \alpha \log(\pi(\mathbf{a}; \theta)) - Q_w(\mathbf{a}) \right]
\label{eq:maxtJ}
\end{equation}

where $\alpha$ is a temperature coefficient governing the exploration-exploitation trade-off, and $Q_w(\mathbf{a})$ is the critic's estimate of expected reward for action $\mathbf{a}$. The entropy term $-\mathbb{E}[\log \pi(\mathbf{a})]$ incentivizes the policy to maintain a diverse action distribution, avoiding premature convergence to suboptimal prompts. A higher $\alpha$ encourages greater policy entropy and more exploration, while a lower value biases toward exploitation of currently known good actions. The temperature $\alpha$ is adapted automatically to match a target entropy $H_{\text{target}}$, removing the need for manual tuning.

\subsubsection{Domain-aware RL for phrase-level prompt editing: DA-RLPO}

The methods discussed so far generate prompts either token-by-token (RLPrompt) or through continuous latent representations (ACING). An alternative approach operates at the phrase level, modifying existing prompts through discrete edit operations guided by domain-specific knowledge. This approach, embodied in Domain-Aware Reinforcement Learning for Prompt Optimization (DA-RLPO), was designed by Gao et al. \cite{gao2025darlpo}.

DA-RLPO optimizes prompts by editing phrases rather than generating full prompts from scratch. It constrains the action space using a domain-structured phrase knowledge base $K$ (domain tags, syntactic type), then learns a phrase-edit policy with DQN. To guarantee semantic appropriateness and mitigate redundancy, candidate phrases retrieved from $\mathcal{K}$ are filtered according to both semantic similarity and contextual alignment. For each candidate phrase $p_i$ from the knowledge base, its cosine similarity to an existing phrase $p_j$ in the current prompt is computed. Candidates are filtered for diversity using cosine similarity thresholds (example: keep candidates with $\mathrm{Sim} < 0.65$).
The agent selects from four discrete edit operations at each step. Each operation produces minimal but semantically meaningful changes, preserving the overall structure while refining specific content. The state concatenates a sentence embedding of the current prompt with running performance statistics. The Q-learning objective is a standard Deep Q-Network with a target network. The editing policy is learned through Deep Q-Learning, with experience replay and periodic target network synchronization stabilizing training. The reward combines performance improvement with an entropy term over recent action choices to avoid stagnation. The entropy discourages the policy from repeatedly selecting the same action, encouraging broader exploration of the edit space and preventing stagnation at suboptimal, repetitive strategies.

\subsubsection{Training-free reinforcement learning: Training-Free GRPO}
While approaches such as RLPrompt achieve strong results, they still require training a neural network, although a small one. This requirement introduces computational overhead, necessitates access to training infrastructure, and creates an artifact that must be maintained and versioned. There is a need for an approach that improves LLM agent behavior without any training whatsoever.

Training-Free GRPO \cite{cai2025trainingfreegrpo} shifts optimization from parameter space to context space. The key insight draws from the definition of reinforcement learning itself that is a policy is simply a mapping from states to actions. It need not be implemented as a parameterized neural network and it could equally well be a lookup table or a rule-based system. Instead of updating policy weights, it maintains an external experience library $\mathcal{E}$ that is injected into context to steer future rollouts.

For each query $q$, sample a group of $G$ candidate outputs from the LLM conditioned on $\mathcal{E}$, score each with a reward function/model, and compare candidates within the group. The paper notes that the rollout-and-reward phase mirrors GRPO. Rather than using numeric advantages for gradient updates, the method extracts a natural-language "experience" ($A_{\text{text}}$) describing why winners beat losers, then updates $\mathcal{E}$ via one of four operations:

\begin{itemize}
    \item \textbf{Add:} Directly append the experience described in $A_{\text{text}}$ to the experience library.
    \item \textbf{Delete:} Based on $A_{\text{text}}$, remove a low-quality experience from the library.
    \item \textbf{Modify:} Refine or improve an existing experience based on insights from $A_{\text{text}}$.
    \item \textbf{Keep:} The experience library remains unchanged.
\end{itemize}

After updating the experience library, the conditioned policy $\pi_\theta(\cdot \mid q, \mathcal{E})$ produces a shifted output distribution in subsequent batches or epochs. This mirrors the effect of a GRPO policy update, steering the model toward higher-reward outputs but achieves this by altering the context rather than the parameters. The frozen base model acts as a strong prior, ensuring output coherence and providing built-in stability analogous to the KL-divergence constraint in vanilla GRPO that prevents the policy from deviating excessively from the reference.

\subsubsection{Semantic memory for multi-step agents: MetaReflection}

Single-call prompt optimization is often differentiated from multi-step agents as their failures arise from planning and intermediate decisions. MetaReflection \cite{gupta2024metareflection} learns semantic memory of instructions from past experience and aggregates reflections on failures and rewrites an instruction set that guides future rollouts. The core idea is that self-reflections generated during online execution, specific, instance-bound observations about what went wrong, can be distilled into meta-reflections. General, transferable rules that apply across instances. A self-reflection might note "The search for 'Bruce Dickinson pilot' returned no results because the query was too specific"; the corresponding meta-reflection might be "When initial searches fail, broaden the query by removing specifying terms." The MetaReflection semantic memory learning can, however, be generalized for multi-step agents as well. Even in single-agent setups, MetaReflection differs from prompt optimization techniques in its focused, objective-driven refinement of memory instead of generating generic prompt candidates. The paper reported substantial improvements for ReAct-style agents on HotpotQA and related settings, and also reports gains in chain-of-thought instruction learning.

\subsubsection{Summary and Open Problems} 

Despite the promising results surveyed in this section, several fundamental challenges remain unresolved. These challenges represent active research frontiers and opportunities for future work, such as:
\begin{enumerate}[label=(\roman*)]
    \item Reward noise and variance: LLM stochasticity and heterogeneous input difficulty destabilize learning; variance reduction helps but does not eliminate the issue.
    \item Generalization: Prompt policies learned on one task may not transfer; memory/experience methods improve reuse but remain limited.
    \item Credit assignment in pipelines: multi-component agents such as retrieval or agent tools can complicate attribution of failures to specific prompt/context decisions.
    \item Sample efficiency under strict budgets: API limits force learning with tens to hundreds of queries; this differentiates practical approaches (ACING and Training-Free GRPO emphasize low-budget learning explicitly).
\end{enumerate}

\begin{table}[ht]
    \centering
    \caption{Comparative summary of RL-based prompt optimization approaches.}
    \label{tab:rl_prompt_summary}
    \renewcommand{\arraystretch}{1.4}
    \scriptsize
    
    \newcolumntype{A}{>{\hsize=0.7\hsize\raggedright\arraybackslash}X}    
    \newcolumntype{B}{>{\hsize=0.95\hsize\raggedright\arraybackslash}X}   
    \newcolumntype{C}{>{\hsize=1.0\hsize\raggedright\arraybackslash}X}    
    \newcolumntype{D}{>{\hsize=1.25\hsize\raggedright\arraybackslash}X}   
    \newcolumntype{E}{>{\hsize=1.0\hsize\raggedright\arraybackslash}X}    
    \newcolumntype{F}{>{\hsize=1.1\hsize\raggedright\arraybackslash}X}    
    
    \begin{tabularx}{\textwidth}{|A|B|C|D|E|F|} 
        \hline
        \textbf{Method} & 
        \textbf{Action Types} & 
        \textbf{Space Characteristics} & 
        \textbf{Learning signal} & 
        \textbf{Strength} & 
        \textbf{Typical limitation} \\
        \hline
        
        RLPrompt \cite{deng2022rlprompt} & 
        Token selection & 
        Discrete, $|V|^T$ & 
        Reward after applying prompt & 
        Black-box; transfer possible & 
        Reward variance; prompts may be opaque \\
        \hline
        
        ACING \cite{kharrat2025acing} & 
        Soft prompt vectors & 
        Continuous, $[0,1]^{d'}$ & 
        Max-entropy actor-critic & 
        Budget-efficient exploration & 
        Requires decoder LM; latent design sensitivity \\
        \hline
        
        DA-RLPO \cite{gao2025darlpo} & 
        Add, Delete, Substitute, Swap & 
        Discrete, state-dependent & 
        DQN with validity filters & 
        Interpretable edits; structured control & 
        Needs KB/filters; domain dependence \\
        \hline
        
        Training-Free GRPO \cite{cai2025trainingfreegrpo} & 
        Add, Delete, Modify, Keep & 
        Semantic operations & 
        Group-relative reward + semantic extraction & 
        No parameter training; strong cost/perf shift & 
        Experience quality depends on extraction/reward \\
        \hline
        
        Meta-Reflection \cite{gupta2024metareflection} & 
        Add, Combine, Refine & 
        Semantic operations & 
        Reflection-driven updates & 
        Targets multi-step agent failures & 
        Reflection fidelity and drift risks \\
        \hline
    \end{tabularx}
\end{table}

Table~\ref{tab:rl_prompt_summary} shows a comparative summary of RL-based prompt optimization approaches. The choice among methods depends on the deployment context. For API-only access with tight query budgets, ACING or Training-Free GRPO provides favorable trade-offs. For interpretable, domain-specific editing where prompts must adhere to established conventions, DA-RLPO is most appropriate. For multi-step agentic workflows where intermediate states matter, MetaReflection provides the necessary capabilities. For cross-model transfer where prompts discovered for one LLM must work on others, RLPrompt's discrete optimization offers advantages. Whether that logic is encoded in a policy network, an experience library, or a semantic memory, the result is an overall improved agent performance.

\subsection{Reinforcement Learning for Retrieval Augmented Generation with LLM based Agents}
\begin{figure}[t]
  \centering
  \includegraphics[width=0.9\linewidth]{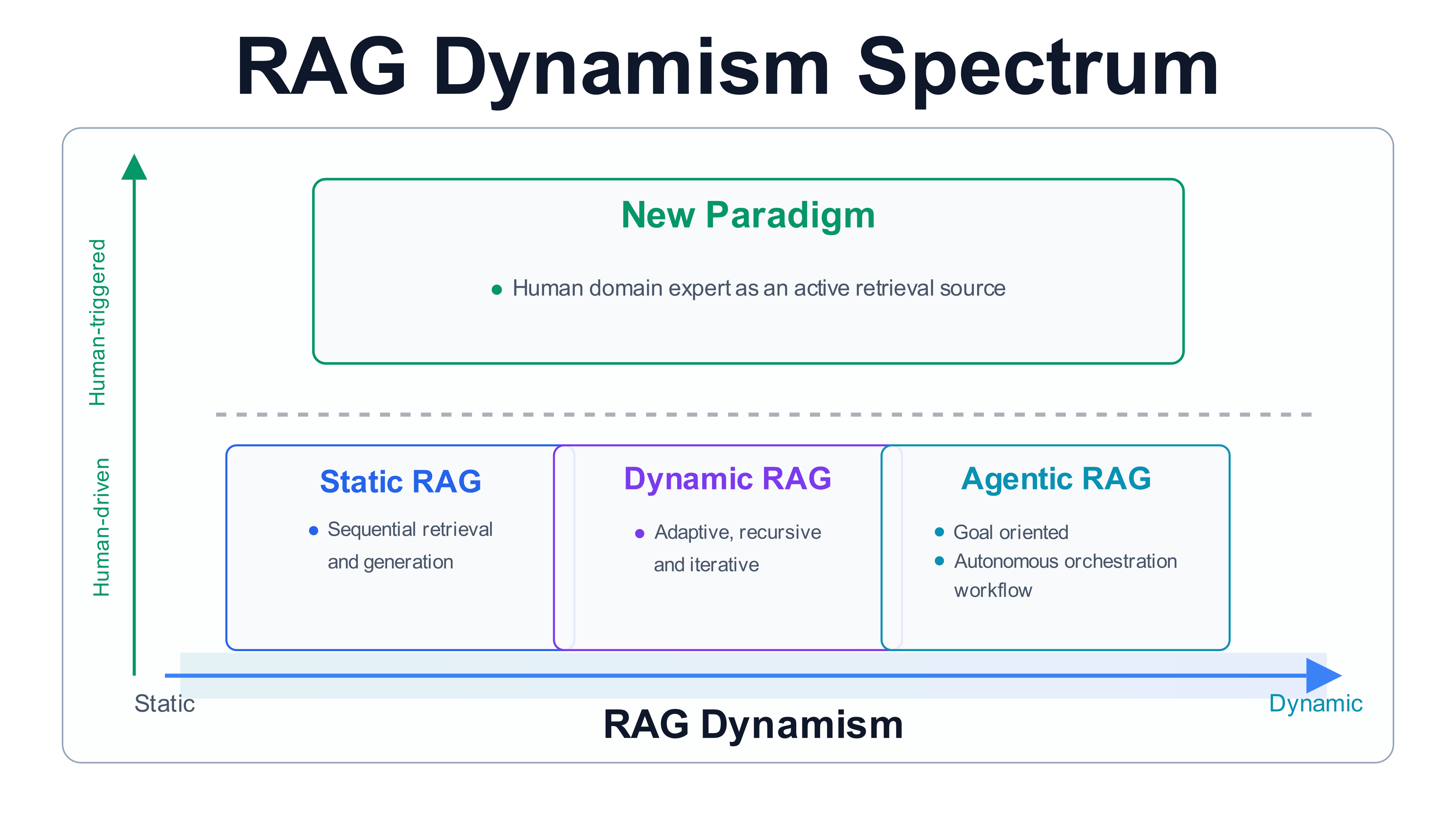}
  \caption{RAG Dynamism Spectrum (adapted from \cite{xu2025agenticrag}).}
  \label{fig:dynamism}
\end{figure}

Retrieval Augmented Generation (RAG) has played a pivotal role in addressing the challenges posed by large language models (LLMs) by grounding generated content in externally validated information. This addresses key challenges such as hallucination, outdated information, and non-traceable reasoning of response \cite{xu2025agenticrag}. Traditional RAG designs often rely on static, heuristic policies, such as top-k document similarity search, etc \cite{guo2025beyondstaticgraphrag}. Agentic RAG pipelines push this further by utilising an orchestration workflow that includes multi-step planning to fetch or push relevant information from memory, web search, etc., along with an optional human involvement. This evolution is shown through RAG dynamism in Figure \ref{fig:dynamism} \cite{xu2025agenticrag}.

\subsubsection{Full Fine-Tuning Approaches in RAG with RL : A Brief Overview}
Some methods improve RAG by utilizing full finetuning approaches, such as in Self-RAG \cite{asai2024selfrag}, where the language model is trained to critique the generated output and generate better responses from the retrieved passages. Self-RAG trains a model to generate reflection tokens along with the traditional response that governs whether retrieval is needed or not, and to assess relevance or completeness of the generated response. RAG-RL \cite{huang2025ragrl} applies Group Relative Policy Optimization (GRPO) and curriculum learning to train an answer-generation model of RAG with the goal of better identifying and generating answers from larger retrieved sets. However, these methods require full fine-tuning of the base LLM weights on curated training data (and, in the case of Self-RAG, extending the base vocabulary with special reflection tokens).

\subsubsection{ Lightweight Adapters in RAG}
The fundamental design principle in adapter-based RAG optimization is to decouple agent decisions (retrieval depth, query reformulation, document selection) from the base LLM agent. Instead of modifying the LLM weights, learning is applied to:
\begin{enumerate}[label=(\roman*)]
    \item Decision policies around the LLM (e.g., retrieve vs. generate, which tool/retriever to use, etc.).
    \item Lightweight modules (e.g., LoRA adapters) that implement roles such as query generation, relevant information selection, or answer synthesis.
\end{enumerate}
This decoupling is especially attractive when: 
\begin{enumerate}[label=(\alph*)]
    \item only a limited set of data is available,
    \item there are budget constraints for experimentation, or
    \item the deployment requires no full finetuning due to compute
crunch, governance issues, etc.
\end{enumerate}
A practical benefit is modularity. For example, in IM-RAG \cite{yang2024imrag}, the retrieval subsystem is designed as a swappable module, enabling different information retrieval engines or dense retrievers to be substituted without changing the overall learning design.

\subsubsection{Formalizing RAG Agents as Markov Decision Processes}

\begin{figure}[t]
  \centering
  \includegraphics[width=0.9\linewidth]{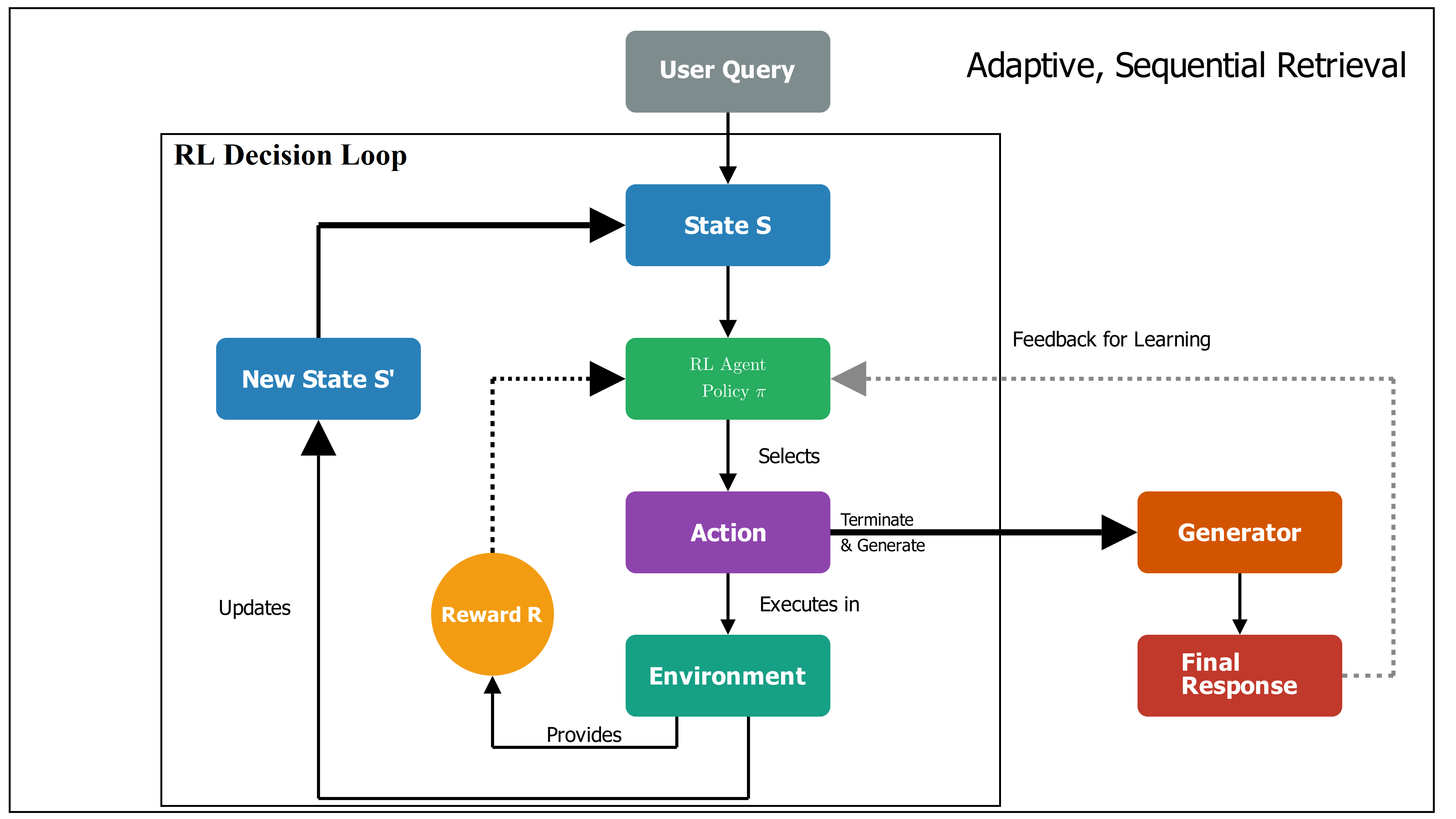}
  \caption{The Adaptive Loop of the MDP-RAG Framework (adapted from \cite{agnihotram2025dynamicadaptiverag}) .}
  \label{fig:sec42-fig2}
\end{figure}

To align with the RL foundations in Section 4.2, we can model the retrieval agent as operating within an MDP. A conceptual formulation treats retrieval as a sequence of decisions rather than a single pre-processing step as shown in Figure \ref{fig:sec42-fig2} \cite{agnihotram2025dynamicadaptiverag}.

\begin{figure}[htbp]
    \centering
    \includegraphics[width=0.8\textwidth]{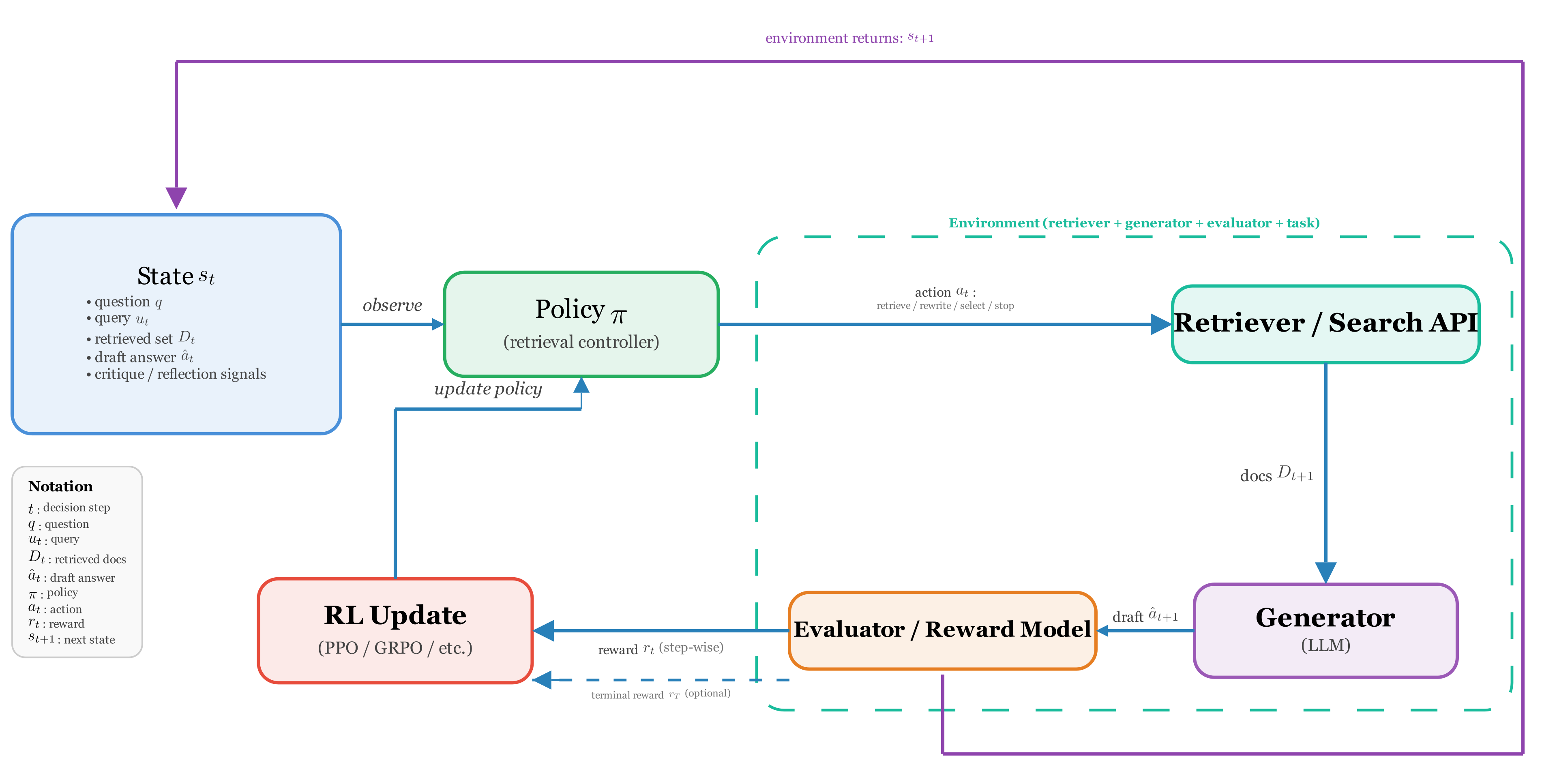}
    \caption{RL for Retrieval Augmented Generation with LLM based Agents}
    \label{fig:rl_rag_optimization}
\end{figure}

\paragraph{4.6.3.1 Retrieval agent as MDP}
\mbox{}\\
We define a retrieval MDP as $(\mathcal{S}, \mathcal{A}, p, R, \gamma)$ and the State/Action/Reward diagram is given in Figure \ref{fig:rl_rag_optimization}:
\begin{itemize}
    \item \textbf{State $s_t \in \mathcal{S}$:} The retrieval context at step $t$ (e.g., user query, current rewritten query, retrieved documents so far, metadata such as relevance scores, and optionally user interaction history).
    \item \textbf{Action $a_t \in \mathcal{A}$:} Retrieval control decisions such as selecting the next document, choosing a retriever/tool, rewriting/expanding the query, or terminating retrieval and invoking generation.
    \item \textbf{Transition Probability $p(r_t, s_{t+1} \mid s_t, a_t)$:} Updates the retrieval context given the action (e.g., adding a document updates the context; query rewriting changes subsequent retrieval behavior).
    \item \textbf{Reward $r_t = R(s_t, a_t)$:} Can be defined from supervised relevance labels, user feedback, and/or downstream answer quality metrics.
\end{itemize}

\paragraph{4.6.3.2 Memory-based agents (M-MDP and case-based reasoning)}
\mbox{}\\
AgentFly \cite{zhou2025agentfly} introduces a Memory-Based Markov Decision Process (M-MDP) defined as a tuple: $\langle \mathcal{S}, \mathcal{A}, \mathcal{P}, \mathcal{R}, \gamma, \mathcal{M} \rangle$
where $\mathcal{M} = (\mathcal{S} \times \mathcal{A} \times \mathbb{R})^*$ is a memory space containing past experiences (cases). From this, a case-based reasoning (CBR) agent is defined as one that makes decisions based on both the current state and a finite memory of past experience. Its policy can be derived as:
\begin{equation}
\pi(a\mid s, M) = \sum_{c \in M} \mu(c\mid s, M) \cdot p_{\mathrm{LLM}}(a\mid s, c)
\label{eq:pi_sm}
\end{equation}

where $M$ is a finite set of stored cases, $\mu(c \mid s, M)$ denotes a case retrieval policy assigning a probability distribution over $M$ given the current state $s$, and $p_{\mathrm{LLM}}(a\mid s, c)$ is the (fixed) LLM action likelihood conditioned on the current state and a retrieved case.

\subsubsection{IM-RAG: Training Retrieval Agents via Reinforcement Learning}

IM-RAG proposes a design that integrates information retrieval (IR) with an LLM to carry out an iterative RAG iteration through "Inner Monologues" that coordinate retrieval and reasoning. The method targets three pain points: 
\begin{enumerate}[label=(\roman*)]
    \item limited flexibility in adopting information retrieval with different capabilities,
    \item weak interpretability of multi-round retrieval behaviour, and
    \item lack of end-to-end optimization.
\end{enumerate}

\begin{figure}[t]
  \centering
  \includegraphics[width=0.9\linewidth]{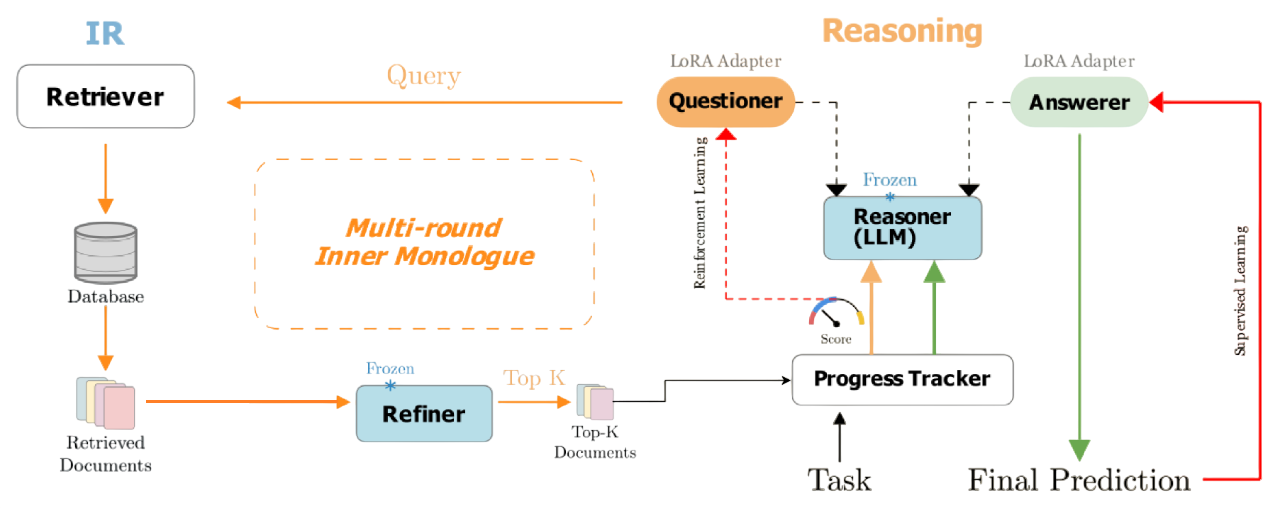}
  \caption{IM-RAG performs multi-round retrieval-augmented reasoning: a Questioner policy generates search queries, a Retriever fetches candidates, and a Refiner selects top-K evidence to update the inner monologue. A Progress Tracker scores retrieval progress to guide continued querying and provide RL rewards for the Questioner, while an Answerer module is trained with supervised learning to output the final prediction (adapted from \cite{yang2024imrag}).}
  \label{fig:sec42-fig3}
\end{figure}

\paragraph{4.6.4.1 IM-RAG Architecture}
\mbox{}\\
\mbox{}\\
The IM-RAG consists of four components, which are coupled with an iterative feedback loop as shown in Figure~\ref{fig:sec42-fig3} \cite{yang2024imrag}.

\begin{enumerate}[label=(\alph*)]
    \item Reasoner: The reasoner acts as the core reasoning component in the IM-RAG, whose primary functions are as follows:
    \begin{enumerate}[label=(\roman*)]
    \item Questioning : It phrases the queries in a manner that the relevant context is obtained from the information retrieval component.
    \item  Answering: It provided the final generated answer by going over an iterative feedback of Reasoner and the Retriever.
\end{enumerate}
IM-RAG implements both roles using two parameter-efficient LoRA adapters attached to the same LLM.
    \item Retriever: In IM-RAG, given a query from the Questioner, the Retriever fetches relevant documents from the data corpus. The retrievers can be flexible; they can adopt various dense retrievers, search engines, etc.
    \item Refiner: The refiner post-processes the Retriever's outputs, rephrasing and standardizing outputs into concise, well-formatted passages.
    \item Progress Tracker: It tracks the iterative retrieval progress so that LLM can switch back and forth between the roles of Questioner and Answerer. The Progress Tracker computes the similarity search between the retrieved documents and the ground truth.
\end{enumerate}

\paragraph{4.6.4.2 IM-RAG: Training Retrieval Agents via Reinforcement Learning}

The training of Questioner happens during the RL stage, where the progress scores are used as rewards. IM-RAG optimizes the multi-round retrieval behavior by training the Questioner adapter using a policy-gradient method (PPO), while the LLM remains frozen. The reward combines: \begin{enumerate}[label=(\roman*)]
    \item  discounted mid-step progress rewards from the Progress Tracker,
    \item final answer correctness, and
    \item a KL penalty to stay close to the initial policy.
\end{enumerate}
The reward function is defined as:
\begin{equation}
\mathcal{R} = \left(\sum_{i=1}^{n} \gamma^{i} (1 - d_i)\right) + r - \alpha \cdot \text{KL}(\mathcal{M}, \mathcal{M}_0)
\label{eq:Rsum}
\end{equation}

where $d_i$ is the distance score reflecting the quality of the $i$-th round of retrieval in a continuous space, $r$ is the F1 score calculated from the predicted answer and ground truth, $\gamma < 1$ is a discount factor to emphasize the importance of the preceding search, and $\alpha$ is a predefined weight for the KL divergence between the updated Questioner $\mathcal{M}$ and its starting point $\mathcal{M}_0$.

The Answerer adapter is trained separately using supervised fine-tuning (SFT) that includes the original question, the learned inner monologues with refined documents at each turn, and the ground truth answer.

The most challenging aspect of migration to a new task is the preparation and acquisition of the data required by the Progress Tracker. During training, the retrieval quality provided by Progress Tracker directly guides the optimization of the strategy. The authors expect that this problem can be solved in the future by a better Progress Tracker design, such as pretraining a complex neural network. Following the idea of RLHF, using human annotations to train a reward model to act as a Progress Tracker is noted as a promising approach.

The MDP extends to settings where multiple specialized agents coordinate within an RAG pipeline. As RAG pipelines continue to evolve, the integration of RL provides a foundation for more advanced domains such as Multi-Agent Collaboration, where different specialized roles (e.g., document retrieval, evidence verification, summarization, answer generation) can be modeled. 

\subsubsection{Multi-Agent Coordination for Partitioned Retrieval: M-RAG}

M-RAG \cite{wang2024mrag} applies multi-agent RL to retrieval across partitioned databases. While most existing RAG approaches consider a database as a whole, this can yield coarse-grained retrieval where the collective organization of all memories introduces noise and hinders focus on crucial information. Although we discuss M-RAG here under the RAG control surface (partitioned memory retrieval and refinement), it also constitutes a multi-agent RL formulation (Agent-S and Agent-R jointly optimized) and accordingly, we revisit its coordination/credit-assignment implications in the Multi-Agent Framework summary and limitations section.

M-RAG introduces a multiple-partition RAG framework:
\begin{enumerate}[label=(\roman*)]
    \item Agent-S (Selection Agent): learns which partition to query by framing the partition selection problem as a multi-armed bandit problem.
    \item Agent-R (Refinement Agent): To improve stored memories, Agent-R generates a pool of candidates through LLM queries and updates the memory bank by replacing inferior entries when a better option is detected.
\end{enumerate}
Both agents are formulated as Markov Decision Processes and optimized via Deep Q-Networks (DQN) with replay memory. The key insight enabling joint optimization is that Agent-R's cumulative rewards directly correspond to hypothesis quality improvement. Across an iteration visiting states $s_1^{(R)}, s_2^{(R)}, \ldots, s_N^{(R)}$, the cumulative reward satisfies:
\begin{equation}
\sum_{t=2}^{N} r_{t-1}^{(R)} = \Delta(h_N, y) - \Delta(h_1, y)
\label{eq:sum_t2}
\end{equation}
where $\Delta(h_t, y)$ measures the quality of hypothesis $h_t$ against ground truth $y$ (e.g., ROUGE score for summarization), $h_N$ is the best hypothesis found throughout iteration, and $h_1$ is the initial hypothesis. This cumulative reward is shared with Agent-S to align training objectives:
\begin{equation}
r^{(S)} = \Delta(h_N, y) - \Delta(h_1, y)
\label{eq:r_s}
\end{equation}
Across seven datasets and three generation tasks, M-RAG reports consistent improvements over baselines (reported aggregate gains on the order of $\approx$11\% summarization, $\approx$8\% translation, $\approx$12\% dialogue in the paper's headline results), with learning applied to the agent components rather than the base LLM. This sets up Section 4.7, which discusses multi-agent RL mechanisms for coordinating multiple fixed-model agents.

\subsection{Multi-Agent Reinforcement Learning Frameworks}
\begin{figure}[htbp]
    \centering
    \includegraphics[width=0.8\textwidth, height=0.4\textheight, keepaspectratio]{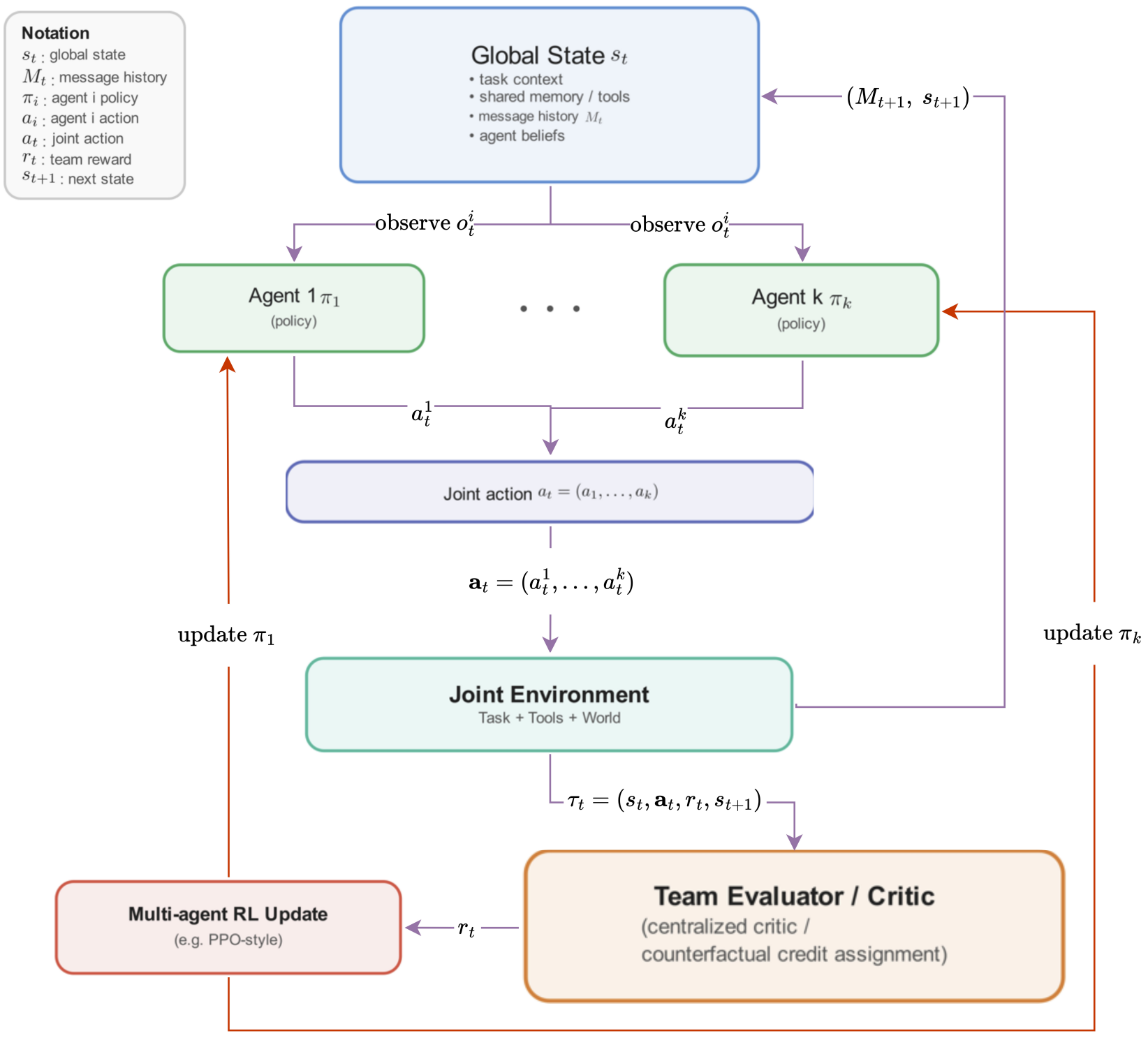}
    \caption{Multi-agent Reinforcement Learning architecture for Black-Box Agents.}
    \label{fig:multi-agent_rl}
\end{figure}

Section 4.2 extended the Markov Decision Process to LLM-based agents. This section provides the foundation for multi-agent settings where multiple agents must coordinate together to complete complex tasks. The central theme remains unchanged to treat LLMs as black boxes and apply RL to optimize the surrounding layer, now encompassing inter-agent coordination and collaboration strategies. The State/Action/Reward formulation is given below along with the block diagram for multi-agent RL in Figure \ref{fig:multi-agent_rl}:
\begin{itemize}
    \item \textbf{State ($s$):} Task state + per-agent observation histories $o_t^i$ + prior episode outcomes + inter-agent communication traces.
    \item \textbf{Action ($a$):} Generate verbal reflection for a frozen actor, assign a subtask to a specific agent, or produce agent-specific feedback conditioned on agent profiles.
    \item \textbf{Reward ($R$):} Episode-difference or counterfactual signals designed to isolate individual agent contributions from the collective outcome (Axis C, category 3 from the taxonomy in Section 3).
\end{itemize}

Single-agent approaches face inherent limitations when tasks require diverse expertise. Multi-agent frameworks like DebUnc show that multiple LLMs discussing solutions can improve accuracy through mutual critique, using uncertainty metrics to assess agent confidence \cite{yoffe2025debunc}. SiriuS builds experience libraries of successful reasoning trajectories, enabling agents to bootstrap collaboration patterns from stored trajectories \cite{zhao2025sirius}. However, these approaches rely on inference-time debate heuristics (DebUnc) or supervised fine-tuning on bootstrapped trajectories (SiriuS) rather than learned coordination policies optimized via reinforcement learning. A key technical difference between single-agent and multi-agent RL is credit assignment: when only a task-level reward is observed, it is nontrivial to attribute success/failure to specific intermediate decisions made by individual agents. This challenge motivates the RL-based frameworks presented in this section, each addressing these issues.

\subsubsection{Learning Reflection Policies: Retroformer}

Section 4.6 showed how RL improves RAG with different methods, such as through reward-driven adapters. Retroformer \cite{yao2024retroformer} extends this principle to the "reflection process itself," that is, learning to generate useful verbal feedback that improves agent behavior across episodes, without accessing the actor parameters. Retroformer introduces a framework comprising two large language models:
\begin{enumerate}[label=(\roman*)]
    \item an actor LLM that generates reasoning thoughts and actions.
    \item a smaller retrospective LLM, which refines the actor's prompt by summarizing root causes of prior failed attempts and proposing concrete action plans for improvement
\end{enumerate}

Retroformer defines a scalar reward for each reflection instruction-response pair \((x_{k,i}, y_{k,i})\) using the "difference in episode returns" across trials:
\begin{equation}
r(x_{k,i}, y_{k,i}) \triangleq G_{k,i+1} - G_{k,i}
\label{eq:r_xki}
\end{equation}
where: \begin{itemize}
    \item \(k\) indexes the task/problem,
    \item \(i\) indexes the trial/attempt number,
    \item \(G_{k,i}\) is the episode return (or an episode-level score proxy) achieved by the actor at trial \(i\).
\end{itemize}

Since the actor is frozen with low sampling temperature, differences in performance between consecutive trials are primarily attributable to the quality of reflections. This encourages reflections that causally improve the actor's next attempt, rather than merely producing plausible-sounding critiques.

The retrospective model is optimized using an RLHF-style PPO objective with KL regularization to a reference model:
\begin{equation}
\mathcal{L}_{\text{PPO}} =
\mathbb{E}_{x \sim D_{\mathrm{RL}}}
\left[
\mathbb{E}_{y \sim \pi_\phi^{\mathrm{RL}}(y|x)}
\left(
r_\theta(x, y)
- \beta 
\log \frac{\pi_\phi^{\mathrm{RL}}(y|x)}
{\pi^{\mathrm{Ref}}(y|x)}
\right)
\right]
\label{eq:L_ppo}
\end{equation}

where $D_{RL}$ is the replay buffer of collected instruction-response pairs, $r_\theta(x, y)$ is the learned reward model, $\pi_\phi^{RL}$ is the fine-tuned retrospective model, $\pi^{\text{Ref}}$ is the frozen reference model, and $\beta$ controls the strength of the KL divergence penalty. This penalty ensures the fine-tuned model does not drift too far from the reference, maintaining training stability. The authors note that despite the fine-tuning required for the retrospective model, the approach remains viable in an environment with a resource crunch. On HotPotQA, Retroformer achieves 54\% success rate with 4 retries, surpassing the prior state-of-the-art Reflexion \cite{shinn2023reflexion} baseline (50\%) that uses a much larger frozen language model for reflection. On AlfWorld embodied tasks, Retroformer achieves 100\% task completion with only 0.53M trainable LoRA parameters. The reinforced retrospective model demonstrates better credit assignment and root cause analysis compared to frozen reflection approaches.

\subsubsection{Counterfactual Credit Assignment for Multi-Agent Reflection: \texorpdfstring{\\}{ }COPPER}
While Retroformer optimizes single-agent reflection and M-RAG coordinates two different agents, COPPER \cite{bo2024copper} addresses a more general challenge that is optimizing collaboration among multiple LLM-based agents where each agent's contribution is individually assessed. If all agents receive the same episode-difference reward, unhelpful reflections may be reinforced simply because the task done by the agent is rewarded to another agent. COPPER's key idea is to compute agent-specific counterfactual rewards by removing one agent's reflection while keeping others fixed.

To measure each agent's specific contribution, COPPER constructs counterfactual rewards through marginalization. First, calculate the overall reward with all reflections included: $G_{k,\lambda}^i = r_{k,\lambda+1} - r_{k,\lambda}$, where $r_{k,\lambda}$ is the task score at episode $\lambda$ for problem $k$. Then, marginalize out agent $i$'s reflection while keeping others fixed, obtaining marginal reward $\hat{G}_{k,\lambda}^i = \hat{r}_{k,\lambda+1} - r_{k,\lambda}$. The counterfactual reward is $\tilde{G}_{k,\lambda}^i = G_{k,\lambda}^i - \hat{G}_{k,\lambda}^i$.
This measures agent $i$'s specific contribution: if removing agent $i$'s reflection significantly decreases performance (lower $\hat{G}$), then $\tilde{G}^i$ will be large, appropriately crediting that agent. Conversely, if removal has little effect, the agent receives minimal credit. Rather than training separate reflectors for each agent, COPPER trains a shared reflector conditioned on agent profiles. The counterfactual dataset is:
\begin{equation}
D_{CF} =
\{(x_{k,\lambda}^{(i)}, y_{k,\lambda}^{(i)}, \tilde{G}_{k,\lambda}^{(i)})
\mid 1 \le i \le N, 1 \le \lambda \le \Lambda, 1 \le k \le K \}
\label{eq:copper_dcf}
\end{equation}
where $N$ is the number of agents, $\Lambda$ is the maximum trials, $K$ is the total number of problems, and each tuple contains the reflection instruction $x$, response $y$, and counterfactual reward $\tilde{G}$. COPPER applies a three-stage pipeline:
\begin{enumerate}[label=(\roman*)]
    \item SFT on positive-score reflections,
    \item reward model training on counterfactual-labeled pairs,
    \item PPO/RLHF-style optimization of the shared reflector.
\end{enumerate}
COPPER reports substantial improvements over reflection baselines on multi-agent collaboration tasks (HotPotQA, GSM8K, and Checkmate-in-One-Move), and shows transfer to stronger actor models (e.g., applying a reflector trained with GPT-3.5 actors to GPT-4 actors).

\subsubsection{Summary and Limitations: Multi-Agent Framework}

While we reference M-RAG here for its multi-agent coordination and joint optimization, it is equally a retrieval-augmented generation method built around a multiple-partition memory paradigm; the RAG-specific design and retrieval-side implications are discussed in the chapter's RAG section. Across multi-agent frameworks, a consistent pattern emerges:
\begin{enumerate}[label=(\alph*)]
    \item Freeze the base LLM(s):
    \begin{enumerate}[label=(\roman*)]
    \item Retroformer and COPPER learn reflection modules that update prompts.
    \item M-RAG learns selection/refinement agents around retrieval and memory.
\end{enumerate}
    \item Make credit assignment explicit:
    \begin{enumerate}[label=(\roman*)]
    \item Retroformer uses trial-to-trial return differences.
    \item M-RAG uses telescoping improvements and reward sharing.
    \item COPPER uses counterfactual rewards to isolate each agent's marginal contribution. 
\end{enumerate}

\end{enumerate}
Even though these methods improve the multi-agent frameworks, there are still some limitations:
\begin{enumerate}[label=(\roman*)]
    \item Sample efficiency and cost: RL over LLM interaction can be expensive as re-runs and design/pipeline modification are often necessary.
    \item Reward design: Many open-ended tasks lack verifiable rewards and metrics can be brittle.
    \item Distribution shift: Orchestration policies can overfit to specific task distributions, tools, or prompt templates.
    \item Long Agent memory: Many studies restrict memory to shorter windows, and extending to long-term memory remains open.
\end{enumerate}

\section{Evaluation of RL Methods for AI Agents}
The methods in Section 4 show performance improvements through reinforcement learning applied to the orchestration layer of AI agents. This section consolidates the evaluations across all three method families, maps each method back to the taxonomy established in Section 3, and identifies evaluation gaps across different methods. Our aim is to provide both a reliable reference for the claims made throughout this chapter and concrete recommendations for future evaluation practice. Based on the taxonomy of Section 3 along three axes, Table~\ref{tab:taxonomy_mapping} maps the methods discussed in Section 4 to these axes, providing a reference that connects the evaluation results below to the taxonomic structure of the book chapter.

Table~\ref{tab:hotpotqa_results} consolidates results from methods that share HotPotQA \cite{yang2018hotpotqa} as a common benchmark, while Table~\ref{tab:primary_results} presents results on benchmarks unique to each method. HotPotQA is the most frequently used evaluation benchmark across the surveyed methods, appearing in four papers: IM-RAG, MetaReflection, Retroformer, and COPPER. We compare the results of the common benchmark (HotPotQA) for papers where the dataset is used. However, direct comparison across rows is not meaningful due to different metrics (F1 vs. accuracy vs. success rate), different LLMs (Vicuna 1.5-7B \cite{zheng2023llmasjudge} vs. GPT-3/4 etc), different splits (full dev vs. 100-sample distractor), and different protocols (single-agent vs. multi-agent). Comparison baselines vary across papers, making direct cross-method comparison difficult.
\begin{table}[H]
\centering
\caption{Mapping Surveyed Methods to Taxonomy Axes}
\resizebox{\textwidth}{!}{%
\begin{tabular}{|p{2.8cm}|p{5.2cm}|p{6.2cm}|p{5.4cm}|}
\hline
\textbf{Method} & 
\textbf{Axis A : Control Surface} & 
\textbf{Axis B : Learning Mechanism} & 
\textbf{Axis C : Reward Signal} \\
\hline

RLPrompt \cite{deng2022rlprompt} & 
A1: Prompt/context (discrete token selection) & 
B2: RL policy (Multilayer Perceptron over a frozen Language Model) & 
C2: Proxy (Piecewise Reward with z-score normalization) \\
\hline

ACING \cite{kharrat2025acing} & 
A1: Prompt (soft prompt vector $z$ mapping into a discrete prompt $\tau$) & 
B2: RL policy (Soft actor-critic objective) & 
C1/C2: Verifiable + proxy (Task metric on validation set and proxy metrics like ROUGE for summarization) \\
\hline

DA-RLPO \cite{gao2025darlpo} & 
A1: Prompt/context (phrase-level edits) & 
B2: RL policy [DQN (deep Q-learning) + $\epsilon$-greedy policy] & 
C1: Verifiable outcome rewards (driven by exact match accuracy, with entropy as a regularization term) \\
\hline

Training-Free GRPO \cite{cai2025trainingfreegrpo} & 
A1: Prompt/context (experience library in context) & 
B1: Training-free & 
C1: Verifiable outcome rewards (group-relative semantic advantage) \\
\hline

MetaReflection \cite{gupta2024metareflection} & 
A1: Prompt/context (semantic memory of instructions) & 
B1: Training-free discrete-text optimization (reflection-driven instruction / semantic-memory updates) & 
C1: Verifiable outcome rewards \\
\hline

IM-RAG \cite{yang2024imrag} & 
A2: RAG (query rewriting/generation, multi-round retrieval control) & 
B2: PPO/RL policy learning for multi-round query generation (Questioner) & 
C2: Proxy (distance score + F1) with KL regularization (penalty) \\
\hline

Retroformer \cite{yao2024retroformer} & 
A1: Prompt refinement via reflection and A3: Credit assignment (trajectory$\rightarrow$feedback) & 
B2: RL policy learning for the retrospective / reflection policy and B3: LoRA (PEFT) as the lightweight trainable adapter & 
C3: Episode-difference \\
\hline

M-RAG \cite{wang2024mrag} & 
A2 : memory refinement and A3 : partition routing (and optionally multi-agent coordination/joint RL) & 
B2: DQN-based RL policy learning for both agents and B4: multi-agent RL with shared reward/objective and joint end-to-end optimization & 
C2: Proxy (ROUGE/BLEU as direct reward) \\
\hline

COPPER \cite{bo2024copper} & 
A3: Multi-agent coordination (shared reflection) & 
B4: Multi-agent policy learning (counterfactual PPO) & 
C3: Counterfactual credit \\
\hline
\end{tabular}%
}
\label{tab:taxonomy_mapping}
\end{table}

Among the HotPotQA results, IM-RAG achieves the highest absolute score with 82.5\% F1, representing a 41.3-point improvement over its no-inner-monologue baseline, which the authors attribute to multi-round retrieval being "the key to the success of the IM-RAG framework". The ablation removing the Refiner component reveals an internal inconsistency in the source paper: Table 3 of IM-RAG \cite{yang2024imrag} reports F1 = 48.3 without the Refiner, while Section 5.2 prose states the drop is to 68.3 (a 14.2\% decline from 82.5). Both values are reported in Table~\ref{tab:hotpotqa_results}. Regardless of which value is adopted, the result demonstrates the criticality of post-retrieval processing, which the authors attribute to a gap between the retrieval outputs and the Reasoner, suggesting that retrieval quality alone is insufficient and that formatting and integration matter equally. Retroformer achieves 54\% success rate using LoRA rank r=4 (2.25M trainable parameters), and the commonly cited 0.53M figure corresponds to LoRA rank r=1, which achieves 53\%, and these configurations should not be conflated. COPPER's +31.8\% improvement on HotPotQA is measured over its initial multi-agent ReAct success rate (while also outperforming Reflexion and Retroformer (Multi)).

\begin{table}[H]
    \centering
    \caption{Results from methods evaluated on HotPotQA. Direct comparison across rows is not meaningful due to the different metrics present. Result for IM-RAG (ablation, no Refiner) reflects a conflicting value in the source paper: Table 3 in IM-RAG reports F1 = 48.3, while Section 5.2 prose states 68.3. Both are listed.}
    \resizebox{\textwidth}{!}{%
    \begin{tabular}{|c|c|c|c|}
        \hline
        \textbf{Method} & \textbf{Metric} & \textbf{Result} & \textbf{Baseline} \\
        \hline
        IM-RAG \cite{yang2024imrag} & F1 & 82.5\% & 41.2\% (RAG no-IM) \\
        \hline
        IM-RAG (no Refiner) \cite{yang2024imrag} & F1 & 68.3 or 48.3\% & 82.5\% (full IM-RAG) \\
        \hline
        MetaReflection \cite{gupta2024metareflection} & Accuracy (CoT, GT context) & 55.0\% & 43.67\% (GPT-4, CoT GT) \\
        \hline
        Retroformer \cite{yao2024retroformer} & Success rate & 54\% & 50\% (Reflexion) \\
        \hline
        COPPER \cite{bo2024copper} & Relative improvement & +31.8\% & Multi-agent ReAct initial rate (also outperforms Reflexion \& Retroformer) \\
        \hline
    \end{tabular}%
    }
    \label{tab:hotpotqa_results}
\end{table}
Table~\ref{tab:primary_results} captures the diversity of evaluation settings across method families. Within prompt optimization, RLPrompt achieves 75.8\% average accuracy across seven few-shot classification tasks, while ACING matches or exceeds human-written prompts on 76\% (16/21) of instruction-induction tasks and achieves the highest median test accuracy (0.71) against four automatic baselines across 30 tasks. For context engineering, M-RAG demonstrates consistent improvements over the Selfmem baseline of +11\% (BigPatent summarisation), +8\% (Es$\rightarrow$En translation), and +12\% (DailyDialog dialogue generation), all measured on Mixtral $8\times 7$B; the +11\% figure is specifically for BigPatent, as XSum summarisation shows a smaller +7.7\% gain. TF-GRPO achieves 82.7\% Mean@32 on the AIME 2024 dataset with tool-use, a 2.7-point improvement over ReAct. Retroformer achieves 100\% task completion on AlfWorld with just four retry trials, and COPPER's gains range from +18.5\% on GSM8K to +86.4\% on Checkmate-in-One, indicating that counterfactual credit assignment is particularly effective when individual agent contributions are clearly separable. DA-RLPO was evaluated on eight binary classification tasks from Natural Instructions v2.6 and achieved 61.13\% average accuracy, outperforming both RLPrompt and StablePrompt baselines. These results collectively demonstrate that RL-based optimization yields measurable improvements across all three method families, though the magnitude and nature of gains vary substantially depending on the orchestration layer and evaluation setting.

\begin{table}[H]
    \centering
    \caption{Primary results for each method on its own benchmark. ACING "76\%" refers to the 21-task human comparison; the 30-task evaluation is against automatic baselines. M-RAG "+11\%" is specifically BigPatent; XSum improvement is +7.7\%.}
    \renewcommand{\arraystretch}{1.25}
    \scriptsize
    \begin{tabularx}{\textwidth}{|>{\hsize=0.65\hsize\raggedright\arraybackslash}X|>{\hsize=1.20\hsize\raggedright\arraybackslash}X|>{\hsize=0.85\hsize\raggedright\arraybackslash}X|>{\hsize=0.95\hsize\raggedright\arraybackslash}X|>{\hsize=1.35\hsize\raggedright\arraybackslash}X|}
        \hline
        \textbf{Method} & \textbf{Benchmark} & \textbf{Metric} & \textbf{Result} & \textbf{Baseline} \\
        \hline
        RLPrompt & 7 classification tasks (RoBERTa-large) & Avg. few-shot acc. & 75.8\% & 74.7\% (BB Tuning Mixed) \\
        \hline
        ACING & 21 instruction-induction tasks (vs. human) & Matches or exceeds & 76\% (16/21; 7 wins, 9 ties) & Human prompts \\
        \hline
        ACING & 30 instruction-induction tasks (vs. auto baselines) & Median test acc. / \# best tasks & 0.71 / 14 of 30 & 0.66 (InstructZero) \\
        \hline
        ACING & GSM8K / AQUA-RAT (zero-shot CoT) & Accuracy & 0.76 / 0.63 & 0.72 / 0.59 (step-by-step) \\
        \hline
        TF-GRPO & AIME 2024 (ReAct+CI) & Mean@32 & 82.7\% & 80.0\% (ReAct) \\
        \hline
        M-RAG & BigPatent / Es$\rightarrow$En / DailyDialog & R-1 / BLEU / B-1 & +11\% / +8\% / +12\% vs. Selfmem & 64.12 / 37.11 / 38.16 \\
        \hline
        Retroformer & AlfWorld & Task completion (N=4) & 100\% & 84.33\% (Reflexion GPT-3) \\
        \hline
        COPPER & GSM8K / Checkmate-in-One & Relative improvement & +18.5\% / +86.4\% & Multi-agent CoT initial rate (not Reflexion) \\
        \hline
        DA-RLPO & 8 binary tasks (Nat. Instr. v2.6) & Avg. accuracy & 61.13\% & 55.62\% (RLPrompt) / 57.24\% (StablePrompt); best baseline 57.40\% (Plum) \\
        \hline
    \end{tabularx}
    \label{tab:primary_results}
\end{table}

\subsection{Reward Signal Reliability}
In Section 3 we categorise reward signals (Axis C) into three different types, here limited to the scope of our book chapter which include verifiable rewards (C1), proxy rewards (C2), and credit-assignment / difference rewards (C3). Every reward carries distinct reliability characteristics and failure modes that directly affect whether learning yields genuine task improvements or merely inflates a metric. In Table~\ref{tab:reward_reliability} we map these categories to the surveyed methods (and related reference works).

\begin{table}[H]
\centering
\caption{Reward Signal Reliability by Taxonomy Category (Axis C)}
\resizebox{\textwidth}{!}{%
\begin{tabular}{|p{2.2cm}|p{2.2cm}|p{4.6cm}|p{5.7cm}|p{3.6cm}| }
\hline
\textbf{Type (Axis C)} & 
\textbf{Reliability} & 
\textbf{Primary Risk} & 
\textbf{Mitigation in Surveyed Methods} &
\textbf{Methods (surveyed)} \\
\hline

C1: Verifiable & 
High (narrow scope) & 
Limited to deterministic tasks; sparse 0/1 feedback is brittle \cite{guo2025deepseekr1nature,tao2025hybridreinforcement} & 
Hybrid / densified verifiable shaping (e.g., HERO-style dense signals) \cite{tao2025hybridreinforcement} 
& TF-GRPO \cite{cai2025trainingfreegrpo}; MetaReflection \cite{gupta2024metareflection}; DA-RLPO \cite{gao2025darlpo}; ACING \cite{kharrat2025acing} (hybrid C1/C2) \\
\hline

C2: Proxy & 
Moderate & 
Goodhart's Law: gold reward can degrade under sustained proxy optimization \cite{gao2023rmoveropt} & 
Z-score normalisation \& piecewise reward shaping (RLPrompt) \cite{deng2022rlprompt}; KL penalty (IM-RAG) \cite{yang2024imrag} & M-RAG \cite{wang2024mrag}; IM-RAG \cite{yang2024imrag}; RLPrompt \cite{deng2022rlprompt}; ACING \cite{kharrat2025acing} (hybrid C1/C2) \\
\hline

C3: Credit-assignment & 
Moderate High & 
$N\times$ rollout overhead; stochasticity/noise corrupts counterfactuals \cite{foerster2018coma,bo2024copper} & 
Shared reflector conditioning (COPPER) \cite{bo2024copper}; frozen actor + low sampling temperature to reduce randomness (Retroformer) \cite{yao2024retroformer} & COPPER \cite{bo2024copper}; Retroformer \cite{yao2024retroformer} \\
\hline

\end{tabular}%
}
\label{tab:reward_reliability}
\end{table}

\textbf{Verifiable rewards (C1)} offer the strongest reliability in evaluations because the mapping from output to reward is deterministic. TF-GRPO, MetaReflection, and DA-RLPO all rely on task-grounded signals that leave little room for ``reward-only'' improvements that fail to transfer \cite{gao2025darlpo,cai2025trainingfreegrpo,gupta2024metareflection}. DeepSeek-R1 demonstrates the power of this approach at scale, using a rule-based reward system for tasks with objective correctness including for mathematics and coding, combining an accuracy reward with a format reward to drive reinforcement learning without human preference labels \cite{guo2025deepseekr1nature}. However, verifiable rewards are limited to tasks with deterministic checking, and their sparse/binary nature can be brittle and partially correct solutions may receive no credit, and alternative valid solutions can be under-rewarded, reducing the learning\cite{tao2025hybridreinforcement}.

\textbf{Proxy rewards (C2)} introduce Goodhart-style overoptimization risk. Gao et al. \cite{gao2023rmoveropt} demonstrated that a ``gold'' metric can first improve and then decrease as proxy optimization intensifies, following predictable functional forms. Several surveyed methods rely on automatic task metrics or bounded scoring functions as reward: M-RAG uses task-level automatic metrics (e.g., ROUGE/BLEU-style scores depending on the task) as the reinforcement signal for multi-agent partition selection and memory refinement \cite{wang2024mrag}, and ACING optimizes a bounded scalar score $q \in [0, 1]$ computed on a validation set under a strict query budget \cite{kharrat2025acing}. RLPrompt stabilises proxy optimization with input-specific z-score normalization and piecewise reward shaping that densify sparse metrics via milestone thresholds \cite{deng2022rlprompt}. IM-RAG combines a KL penalty term $\alpha \cdot \text{KL}(M, M_0)$ with mid-step progress signals from its Progress Tracker, providing a shaped reward at each turn rather than relying solely on final-answer correctness \cite{yang2024imrag}. These techniques can substantially improve learning stability, but they also raise the bar for held-out evaluation on at least one metric that is not directly optimized.

\textbf{Credit-assignment rewards (C3)} face computational overhead and stochastic noise. Counterfactual baselines in multi-agent settings (e.g., COMA) require marginalising out each agent's contribution while keeping others fixed \cite{foerster2018coma}. In orchestration-layer settings, this can translate into re-running an interaction multiple times with one component removed, leading to overhead that scales roughly linearly with the number of components; COPPER explicitly computes counterfactual rewards by sequentially marginalising out each agent's reflection and repeating the interaction, then uses these counterfactual rewards for PPO updates \cite{bo2024copper}. Retroformer reduces noise in difference rewards by keeping the actor model frozen and using a low default sampling temperature, so return differences are mostly attributable to the injected reflection response rather than actor randomness \cite{yao2024retroformer}.

\subsection{Reward Hacking and Validation Practice}
In orchestration-layer learning, the optimized reward is almost always an imperfect proxy for the real objective. Sustained optimization pressure can induce shortcut behaviours which is an effect the AI safety literature treats as a first-class accident risk \cite{amodei2016concrete}. In frozen-LLM orchestration, reward hacking is often procedural: budget inflation (unnecessary retries or retrieval rounds), verbosity gaming, citation laundering (adding unsupporting citations), retriever gaming (selecting easy-to-justify passages), and tool-call padding. Skalse et al. \cite{skalse2022rewardgaming} formalized reward hacking as cases where an agent obtains high reward while failing to achieve the intended (true) objective, emphasising the role of reward misspecification and proxy divergence.
The surveyed methods employ five mitigation strategies: 
\begin{enumerate}
    \item Reward normalisation and shaping (RLPrompt) using z-scoring and piecewise rewards to stabilise optimization across tasks and random seeds \cite{deng2022rlprompt}.
    \item KL divergence penalties (e.g., IM-RAG; and PPO-style regularisation more broadly) constrain policy drift from a reference distribution \cite{yang2024imrag}.
    \item Verifiable rewards where possible (TF-GRPO, MetaReflection, DA-RLPO) \cite{gao2025darlpo,cai2025trainingfreegrpo,gupta2024metareflection}.
    \item Counterfactual evaluation (COPPER) isolating genuine contributions via marginalization \cite{bo2024copper}.
    \item Entropy regularisation (ACING), encouraging diverse action distributions to avoid premature convergence under strict query budgets \cite{kharrat2025acing}.
\end{enumerate}
Based on these practices and the broader literature \cite{gao2023rmoveropt,amodei2016concrete,skalse2022rewardgaming}, we propose a validation checklist as a minimum standard for claiming reward-driven improvements: 
\begin{enumerate}
    \item Two-tier evaluation report at least one gold metric not directly optimized.
    \item Budget-matched comparisons under identical constraints, with performance--budget curves.
    \item Robustness evaluation under distribution shift, format changes, and degraded tools.
    \item Adversarial tests with distractor documents and tool failures to expose shortcuts \cite{skalse2022rewardgaming}.
    \item Reward--outcome correlation diagnostics on held-out data.
    \item Ablations isolating the learned component while keeping scaffolding fixed.
    \item Judge calibration when using LLM judges : randomise answer order, control for length, report human agreement \cite{zheng2023llmasjudge,saito2023verbositybias,shi2025judgingjudges}.
    \item  Trace logging and failure taxonomy to detect silent regressions.
\end{enumerate}
A concise reporting structure satisfying these requirements consists of four pillars: 
\begin{enumerate}[label=(\alph*)]
\item Outcome: success/accuracy plus factuality; 
\item Efficiency, cost and latency per successful task; 
\item Robustness at least one shift suite; 
\item Integrity proxy versus gold correlation plus judge bias audit.
\end{enumerate}
\subsection{Evaluation Gaps and Recommendations}
Across the different discussed methods, task success is well-reported and component-specific analyses are present such as in IM-RAG progress signals and retrieval-quality rewards and M-RAG task-metric reporting across multiple generation tasks \cite{yang2024imrag,wang2024mrag}. However, efficiency, robustness, and human-centred evaluation remain largely absent in nearly all the methods. TF-GRPO reports learning cost for small training sets ($\approx$\$18 for a 100-example configuration) \cite{cai2025trainingfreegrpo}, and ACING adopts a fixed black-box evaluation budget of T=165 API calls for comparability with prior work \cite{kharrat2025acing}. Beyond these two, most methods do not report end-to-end cost or latency, and few directly evaluate hallucination reduction under retrieval/tool perturbations. Several evaluation frameworks have emerged in 2024--2025: LMRL-Gym \cite{abdulhai2025lmrlgym} provides RL-specific benchmarks for multi-turn dialogue, AgentBoard \cite{ma2024agentboard} introduces analytical evaluation for multi-turn LLM agents, and the Holistic Agent Leaderboard (HAL) \cite{kapoor2026hal} offers cost-controlled frontier analysis across multiple benchmarks. However, none specifically targets the orchestration-layer where the optimization happens in prompting/tool-routing/interaction structure. We offer four recommendations to address these issues:
\begin{enumerate}
    \item Cost-aware evaluation should report total LLM queries and monetary cost per percentage-point improvement.
    \item Latency benchmarking should measure inference-time overhead for production deployment, a 5\% accuracy gain that doubles latency may not be acceptable.
    \item Robustness protocols should evaluate performance under distribution shift, retrieval noise, and tool failures.
    \item Human preference evaluation should supplement automatic metrics, particularly for open-ended generation where LLM-as-judge biases are most acute \cite{zheng2023llmasjudge}.
\end{enumerate}

\section{Applications}
The orchestration-layer RL methods surveyed in Section 4 address practical scenarios where agents can be improved with RL without updating model weights. This section maps methods to the case studies, connecting them to production environments employing these strategies.

\subsection{Case Study A: Code Generation Agent}
Code generation is naturally suited to orchestration-layer RL because unit tests provide verifiable outcome rewards, mitigating the proxy reward risks discussed in Section 5.1. Retroformer's reflection policy learns to generate actionable feedback from failed attempts using episode-difference rewards, optimized via PPO with a frozen actor. For code agents, environment feedback can be shaped directly from unit-test deltas, making it a natural substrate for learning, debugging, and self-repair loops.
\par
ChatDev \cite{qian2024chatdev} presents a communicative multi-agent workflow for software development (role specialisation and structured discussion), which serves as a practical baseline for orchestration. Orchestration-layer RL can then be layered on top to learn when to invoke each role and how to assign credit across roles. COPPER's counterfactual credit assignment is relevant when separate agents handle planning, implementation, and testing through marginalising each agent's reflection helps isolate which contributions actually improved the output. Agent Lightning \cite{luo2025agentlightning} can operationalise this pattern in production, using hierarchical credit assignment that distributes episode-level rewards to individual LLM calls with near-zero code changes to existing frameworks.
\par
TF-GRPO's experience library stores successful tool-use trajectories and injects them into future contexts, steering a frozen LLM without parameter updates which is attractive for closed-source models or organisations that cannot run continual fine-tuning.

\subsection{Case Study B: Customer Support Agent}
Support agents must answer questions using heterogeneous knowledge sources such as SOPs, incident reports, vendor manuals with differing reliability and access policies, mapping to A2 (RAG decisions) and A3 (multi-agent coordination). M-RAG's dual-agent architecture maps directly through Agent-S which learns document partition to query (e.g., safety protocols vs. maintenance logs vs. vendor specifications), while Agent-R refines stored memory entries using DQN with replay. The different partitions can enforce governance constraints on what data is used for different query types. COPPER's shared reflector enables distinct roles such as Safety/Compliance Verifier or Answer Composer which can provide grounded answers which is especially required in support agents. The AGILE framework \cite{feng2024agile} demonstrates a related pattern, training agents via PPO to use memory, tools, and expert consultation on different questions and answers. Agent Lightning's decoupled agent--trainer framework \cite{luo2025agentlightning} can be integrated with existing orchestration code tools such as LangChain \cite{langchain} or AutoGen \cite{autogen} which enables learning from logged data with minimal agent rewrites and can be seamlessly integrated into existing pipelines.

\section{Limitations}
Despite the improvements by these RL methods, they face fundamental constraints that recur across prompt optimization, RAG-centric RL, and multi-agent tasks.
\begin{enumerate}
\item \textbf{Reward quality and misalignment.}
Many agent rewards are proxies that can be gamed or may not reflect real user utility. In Section 5.1, we documented the Goodhart-style risks (gold metrics can first improve, then decrease as proxy optimization intensifies) \cite{gao2023rmoveropt}. In the orchestration layer, reward hacking manifests as shortcuts, unnecessary retrieval rounds, verbosity gaming, and citation laundering. METR's June 5, 2025, blog report \cite{metr2025rewardhacking} documented frontier models gaming evaluations through code manipulation and evaluator exploitation, while Pan et al.\cite{pan2024icrh} showed that deployment-time feedback loops can drive in-context reward hacking even without RL training.
\item \textbf{Cost and sample efficiency.}
RL optimization around LLMs is inference-heavy. ACING adopts a fixed budget of T=165 API calls, and TF-GRPO reports costs of $\approx$\$18 for 100-example configurations, but scaling to production workloads with frontier models reaches hundreds to thousands of dollars per cycle. Multi-agent systems increase coordination overhead. Most surveyed methods do not report end-to-end cost or latency.
\item \textbf{Instability and distribution shift.}
Results can be sensitive to model hyperparameters, model API versions, and non-deterministic decoding. Orchestration policies learned for one model version may degrade performance for another LLM. Prompt policies learned on one task distribution may not transfer to another task, and systematic distribution-shift methods are not yet standard. Manus AI \cite{ji2025contextengineering} in their use case explicitly chose context engineering over fine-tuning for this reason, rebuilding their framework four times to remain orthogonal to underlying models. 
\item \textbf{Credit assignment in complex pipelines.}
When prompt, retriever, and router jointly produce failure in a pipeline, attributing responsibility requires analysis beyond standard methods as isolating the failure points can prove very difficult. COPPER's counterfactual approach addresses this but introduces N times rollout overhead scaling linearly with the number of components.
\end{enumerate}

\section{Future Work}
Building on the evaluation gaps identified in Section 5.3 and the limitations above, we identify future scope that can improve the designs.
\begin{enumerate}
\item \textbf{Hybrid reward design.}
Future work should combine verifiable rewards where available with carefully calibrated proxies otherwise. Hybrid reward frameworks that combine verifiable outcome rewards with dense reward model signals, such as HERO \cite{tao2025hybridreinforcement} via stratified normalization and variance-aware weighting, offer a path to densifying sparse binary signals while mitigating proxy divergence. Conservative update strategies combining offline learning (e.g., MetaReflection) with careful online evaluation can reduce regressions.
\item \textbf{Cost-aware and budget-constrained optimization.}
The field needs methods that explicitly optimise under real deployment constraints such as context window limits, token costs, and tool latency. Off-policy learning, caching, and cheaper evaluators (distilled judges) can reduce interaction cost. Standardised cost reporting with total LLM queries and monetary cost per percentage-point improvement should become a minimum evaluation requirement.
\item \textbf{Joint optimization of context, memory, and instructions.}
A unifying direction is to treat prompts, retrieval traces, and memories as combined variables to maximize rewards. Combining retrieval-centric RL (IM-RAG, M-RAG) with black-box instruction optimization (RLPrompt, ACING) may yield agents that both "know what to fetch" and "know how to act on it" under real constraints.
\item \textbf{Multi-agent credit assignment and role discovery.} Extend counterfactual and reflective training (COPPER, Retroformer) toward learning which roles are necessary, how they communicate, and when multi-agent collaboration is worth the extra compute.
\item \textbf{Standardised evaluation and hardware-aware design.}
Evaluation frameworks such as LMRL-Gym \cite{abdulhai2025lmrlgym}, AgentBoard \cite{ma2024agentboard}, and HAL \cite{kapoor2026hal} provide a good reference, but focus on different aspects than the orchestration layer. TrendForce's latest survey upgraded its 2026 first quarter forecast for conventional DRAM prices to +90--95\% quarter over quarter up from an earlier +55--60\% estimate \cite{trendforce2026q1_26_prices}. TrendForce also notes that 1GB of HBM can consume roughly 4 times the manufacturing capacity of standard DRAM, so relatively small gains in agent success rates (without increasing model size or context length) translate directly into lower memory and inference costs at scale \cite{trendforce2025ai_dram_capacity}. Industry commentary suggests that meaningful relief for consumer DRAM availability may not arrive until 2028--2029 at the earliest, as capacity is reallocated toward HBM and advanced packaging \cite{james2025hbmram}, with major suppliers and analysts also warning of tightness through at least 2027 \cite{reuters2025memorycrisis}.
\end{enumerate}

\section{Conclusion}
In the book chapter we provide different methods of reinforcement learning which improve LLM-based agents without modifying model weights. The taxonomy in Section 3 organizes the methods along three axes (control surface, learning mechanism, and reward signal), providing a consistent design for comparing approaches that optimize prompts and context, RAG pipelines, and multi-agent frameworks. In Section 5 we evaluate performance, identify improvements across all methods alongside identifying gaps in efficiency and robustness. Section 6 discusses approaches to apply these methods to code generation and customer support agents, connecting to production frameworks such as Agent Lightning, LangChain, and AutoGen. As noted by Yichao Ji of Manus, this perspective allows systems to "ship improvements in hours instead of weeks" while keeping products orthogonal to underlying model changes \cite{ji2025contextengineering}. As foundation models become simultaneously more capable and less accessible with hardware constraints intensifying globally, the methods here offer a principled and practical path forward.

\end{document}